\PassOptionsToPackage{table}{xcolor}
\documentclass[sigconf,nonacm]{acmart}

\AtBeginDocument{%
  }

\usepackage{amsmath}
\usepackage{algorithm}
\usepackage{algpseudocode}
\usepackage{multirow}
\usepackage{booktabs}
\usepackage{graphicx}
\usepackage{makecell}
\usepackage{colortbl}
\usepackage{adjustbox}
\usepackage{tabularx}
\usepackage{array}
\usepackage[normalem]{ulem}
\usepackage{arydshln}
\usepackage[most]{tcolorbox}

\usepackage{xurl}      
\usepackage{placeins}  

\definecolor{mofPromptTitle}{HTML}{4B4E59}
\definecolor{mofPromptBody}{HTML}{F4F4FA}
\definecolor{mofPromptFrame}{HTML}{737783}

\usepackage{needspace}
\definecolor{conditionrow}{HTML}{EAF1FB}

\newcommand{\best}[1]{\textbf{#1}}
\newcommand{\second}[1]{\uline{#1}}

\usepackage[most]{tcolorbox}
\usepackage{xparse}

\usepackage{xurl}

\tcbset{
  mofpromptbox/.style={
    enhanced, 
    breakable,
    width=\linewidth,
    colback=gray!4,
    colframe=gray!55,
    colbacktitle=black!68,
    coltitle=white,
    fonttitle=\bfseries,
    fontupper=\small,
    boxrule=0.65pt,
    arc=2.2mm,
    outer arc=2.2mm,
    left=1.8mm,
    right=1.8mm,
    top=1.5mm,
    bottom=1.5mm,
    before skip=7pt,
    after skip=9pt,
    before upper={
      \raggedright
      \setlength{\parindent}{0pt}
      \setlength{\parskip}{0pt}
    }
  }
}

\begin{document}
\newcommand{\OURS}{MOFAgent}

\title{\OURS{}: A Knowledge-Enhanced Self-Evolving Agent for Accelerated Discovery of Metal--Organic Frameworks}

\author{Hao Wang}

\affiliation{%
  \department{College of Computer Science and Technology}
  \institution{Zhejiang University}
  \city{Hangzhou}
  \state{Zhejiang}
  \country{China}
}
\email{haowang.cs@zju.edu.cn}

\author{Kehua Feng}
\affiliation{%
  \department{College of Computer Science and Technology}
  \institution{Zhejiang University}
  \city{Hangzhou}
  \state{Zhejiang}
  \country{China}
}
\email{kehuafeng@zju.edu.cn}

\author{Jiyu Cui}
\affiliation{%
  \department{Department of Chemistry}
  \institution{University of Liverpool}
  \city{Liverpool}
  \country{United Kingdom}
}
\email{cuijy123@liverpool.ac.uk}

\author{Qiang Zhang}
\affiliation{%
  \department{ZJU-UIUC Institute, International Campus}
  \institution{Zhejiang University}
  \city{Haining}
  \state{Zhejiang}
  \country{China}
}
\email{qiang.zhang.cs@zju.edu.cn}

\author{Keyan Ding}
\affiliation{%
  \department{ZJU-Hangzhou Global Scientific and Technological Innovation Center}
  \institution{Zhejiang University}
  \city{Hangzhou}
  \state{Zhejiang}
  \country{China}
}
\email{dingkeyan@zju.edu.cn}

\author{Huajun Chen}
\affiliation{%
  \department{College of Computer Science and Technology}
  \institution{Zhejiang University}
  \city{Hangzhou}
  \state{Zhejiang}
  \country{China}
}
\email{huajunsir@zju.edu.cn}

\renewcommand{\shortauthors}{Wang et al.}

\begin{abstract}
Metal--organic frameworks (MOFs) have demonstrated strong performance in gas adsorption, storage, and separation. However, their modular construction from diverse metal nodes, organic linkers, and framework topologies gives rise to a vast combinatorial design space, making efficient inverse design challenging. Existing MOF generative models can propose candidate structures, yet they often rely heavily on training distributions, underuse explicit scientific knowledge, and follow one-shot generate-and-screen pipelines that fail to learn from unsuccessful trials. We propose \OURS{}, a knowledge-enhanced self-evolving agent framework for accelerated MOF discovery. \OURS{} integrates MOF knowledge graphs, literature-derived design rules, and historical design experience into an LLM-based planning process, enabling domain-grounded candidate proposal and validation. To improve search under limited proposal budgets, we introduce a self-evolving feedback loop that updates the agent's design strategy from validation results, failure logs, and performance trends. Across three CO$_2$ and H$_2$ adsorption settings, \OURS{} improves the quality and yield of high-performing candidates over task-aligned generative baselines. Budgeted search trajectories show particularly strong performance on
the 0.5-bar CO$_2$ and H$_2$ tasks, while the low-pressure CO$_2$
task remains more competitive. Ablations demonstrate that explicit knowledge provides effective search direction, while outcome-conditioned self-evolution sustains improvement as evidence accumulates. Together, these mechanisms enable accelerated, evaluation-efficient discovery of high-performing MOF candidates.
\end{abstract}




\maketitle

\section{Introduction}

Metal--organic frameworks (MOFs) are a versatile class of crystalline porous
materials assembled from metal nodes and organic linkers according to the
principles of reticular chemistry~\citep{liDesignSynthesisExceptionally1999,yaghiReticularSynthesisDesign2003}.
Their modular structures enable tunable pore environments, large internal
surface areas, and diverse chemical compositions, making MOFs promising for
gas adsorption, storage, separation, catalysis, sensing, and energy
technologies~\citep{furukawaChemistryApplicationsMetalOrganic2013}.
Gas adsorption and storage, in particular, have been extensively investigated
through materials screening and molecular
simulation~\citep{baeDevelopmentEvaluationPorous2011a,getmanReviewAnalysisMolecular2012b}.
The same modularity, however, creates an enormous combinatorial design space. Studies
that enumerate frameworks using topological building rules estimate that this
space contains on the order of $10^{14}$ hypothetical
MOFs~\citep{leeComputationalScreeningTrillions2021}. Exhaustively constructing
and evaluating these candidates through molecular simulations or quantum
chemical calculations is computationally infeasible. The central challenge is
therefore not merely to generate candidate frameworks, but to direct limited
computational evaluations toward valid structures with strong target
performance.

Early computational work approached this challenge through curated or
hypothetical MOF databases followed by large-scale screening. Resources
prepared for computational analysis, including CoRE MOF and QMOF, provide
standardized structures and calculated properties, enabling systematic
evaluation of known frameworks or candidates enumerated in
advance~\citep{chungAdvancesUpdatesAnalytics2019,rosenMachineLearningQuantumchemical2021a}.
Although this paradigm has accelerated MOF screening, it remains a forward
process whose coverage is bounded by the available candidate library.

Generative models move beyond fixed libraries by proposing materials with
desired structural or property characteristics. For general crystalline
materials approaches based on diffusion and flow incorporate periodicity,
geometric equivariance, and property conditioning into structure
generation~\citep{xieCrystalDiffusionVariational2022,jiaoCrystalStructurePrediction2024,zeniGenerativeModelInorganic2025}.
Methods developed specifically for MOFs use diffusion over coarse-grained or
molecular representations, latent representations, language models,
reinforcement learning, and hybrid
architectures~\citep{fuMOFDIFFCOARSEGRAINEDDIFFUSION2024,parkGenerativeArtificialIntelligence2024,parkInverseDesignPorous2024,parkMultimodalConditionalDiffusion2025,badrinarayananMOFGPTGenerativeDesign2025,hanEGMOFEfficientGeneration,cleetonInverseDesignMetalorganic2025}.
These advances make it possible to generate new candidates conditioned on
target objectives rather than screening only a predefined library.

Despite this progress, standalone MOF generative pipelines provide limited
support for search that combines explicit scientific knowledge with iterative
feedback. First, their proposal behavior is often tied to the training data,
objective formulation, and predefined conditioning variables. Second,
scientific knowledge is commonly represented only implicitly in the data or
applied during post hoc analysis; insights about adsorption mechanisms and
chemical feasibility rarely serve as direct guidance during candidate
construction~\citep{anBuildingOpenKnowledge2023,glasbyDigiMOFDatabaseMetal2023}.
Third, most standalone generative methods produce a candidate pool and screen
it once. Invalid
structures, failed simulations, and candidates with low performance are
observed but seldom converted into persistent evidence that can improve later
design decisions.

Large language model (LLM) agents provide a natural basis for closing this
loop because they can interleave reasoning, tool use, observations, and
reflection~\citep{yaoREACSYNERGIZINGREASONING2023,shinnReflexionLanguageAgents}.
Recent materials agents connect LLMs to databases, code execution, synthesis
planning, and computational or experimental
tools~\citep{m.branAugmentingLargeLanguage2024,boikoAutonomousChemicalResearch2023,jiaLLMatDesignAutonomousMaterials2024,zhangMatClawAutonomousCodeFirst2026}.
ChatMOF demonstrates natural-language interaction for MOF prediction and
generation~\citep{kangChatMOFArtificialIntelligence2024}, while LLM4MOF
introduces an interpretable closed-loop workflow that translates chemical
hypotheses into candidate constraints and refines them using database or
simulation feedback~\citep{namInterpretableInverseDesign2026}.
Building on this progress, we investigate how explicit MOF knowledge and
accumulated candidate-level evidence can be consolidated into reusable search
strategies that guide subsequent topology--node--linker proposals.

We propose \OURS{}, a knowledge-enhanced self-evolving agent framework for accelerated
MOF inverse design. Rather than treating
design as a single generation step, \OURS{} couples two forms of guidance in
a closed loop. Structured MOF knowledge and rules derived from the literature
provide priors relevant to the target task over topology, node, and linker
choices. External construction and simulation tools then return verifiable
performance values and diagnostic evidence. The agent preserves records for
individual candidates and distills recurring outcomes into a strategy tailored
to the target property and evaluation condition. Knowledge therefore guides
the initial allocation of evaluations, while self-evolution adapts subsequent
allocations as evidence accumulates. This process is designed to reach regions
with strong candidate performance using fewer expensive evaluations.

Our main contributions are summarized as follows:
\vspace{-2pt}

\begin{itemize}
\item We introduce \OURS{}, an agent framework that grounds candidate planning
in explicit MOF knowledge. It translates evidence from MOF knowledge graphs,
scientific literature, and construction rules into executable proposals over
topologies, nodes, and linkers, while combining complementary proposal sources
to preserve search diversity.

\item We develop a failure-aware self-evolution mechanism that separates
auditable candidate records from task-specific strategies and distills
successful, low-performing, and failed outcomes into guidance for subsequent
evaluations without updating the LLM parameters.

\item We evaluate \OURS{} on three CO$_2$ and H$_2$ adsorption settings
against Random Search and MOF generators configured for the corresponding
tasks. The results demonstrate stronger top-ranked candidate sets and a higher
yield of strong candidates, while budgeted trajectories and ablations isolate
the complementary effects of explicit knowledge and self-evolution on search
efficiency.

\end{itemize}

\section{Related Work}

\subsection{MOF Databases and Property Screening}

Curated databases such as CoRE MOF and QMOF support reproducible
benchmarking and property screening, while hypothetical libraries
expand the candidate space through reticular
recombination~\citep{chungAdvancesUpdatesAnalytics2019,
rosenMachineLearningQuantumchemical2021a,
wilmerLargescaleScreeningHypothetical2012,
colonTopologicallyGuidedAutomated2017,
leeComputationalScreeningTrillions2021}.
These resources enable descriptor models, graph neural networks,
pretraining, and transformers for MOF property
prediction~\citep{shiMachinelearningassistedHighthroughputComputational2020,caoMOFormerSelfSupervisedTransformer2023,kangMultimodalPretrainingTransformer2023}.
However, they primarily support forward screening of a fixed or
enumerated pool rather than adapting candidate selection from
accumulated evidence.

\subsection{Generative Models for MOF Inverse Design}

Generative models move beyond fixed candidate libraries by proposing
new structures conditioned on desired objectives. In general crystal
design, CDVAE, DiffCSP, and MatterGen incorporate periodic geometry,
equivariance, physical validity, and property conditioning into
structure generation~\citep{xieCrystalDiffusionVariational2022,
jiaoCrystalStructurePrediction2024,
zeniGenerativeModelInorganic2025}.

MOF generation introduces additional challenges because of large unit
cells, hierarchical building blocks, diverse topologies, and
chemically heterogeneous pores. Existing methods address these
challenges using diffusion over molecular or coarse-grained
representations, latent representations, language models,
reinforcement learning, and hybrid generative
architectures~\citep{fuMOFDIFFCOARSEGRAINEDDIFFUSION2024,
parkGenerativeArtificialIntelligence2024,
parkInverseDesignPorous2024,
parkMultimodalConditionalDiffusion2025,
badrinarayananMOFGPTGenerativeDesign2025,
hanEGMOFEfficientGeneration,
cleetonInverseDesignMetalorganic2025}.
Qualitative building-block representations have also been explored
for rapid design of high-performing
MOFs~\citep{comlekRapidDesignTopperforming2023}.

These approaches broaden the accessible candidate space and improve
generation toward specified structural or property targets. However,
most learn or condition a proposal distribution before sampling.
Scientific evaluations are then used to rank the generated pool but
generally do not update a persistent decision policy across subsequent
rounds. We therefore use MOFDiff and EGMOF as representative
task-aligned generative baselines.

\subsection{LLM Agents for Materials Discovery}

LLM agents provide a flexible interface for combining reasoning, actions, tool
use, and observations. ReAct and Reflexion establish general patterns for
interleaving reasoning with external feedback and using prior outcomes to
revise later behavior~\citep{yaoREACSYNERGIZINGREASONING2023,shinnReflexionLanguageAgents}.
In chemistry and materials science, ChemCrow, Coscientist, LLMatDesign, and
MatClaw connect LLMs to databases, code execution, planning modules, and
scientific tools for molecular analysis, experiment planning, and materials
optimization~\citep{m.branAugmentingLargeLanguage2024,boikoAutonomousChemicalResearch2023,jiaLLMatDesignAutonomousMaterials2024,zhangMatClawAutonomousCodeFirst2026}.
ChatMOF further demonstrates natural language interaction for MOF prediction
and generation~\citep{kangChatMOFArtificialIntelligence2024}. LLM4MOF\citep{namInterpretableInverseDesign2026} introduces a closed-loop MOF
inverse-design framework that converts interpretable chemical hypotheses into
candidate constraints and refines them through database or live-simulation
feedback. Its diagnostic beams are
designed to attribute performance gains to geometry, chemistry, or metal
choice. In contrast, \OURS{} emphasizes explicit mechanism-based knowledge
enhancement and self-evolving search strategies distilled from accumulated
design outcomes.

\section{Method}
\begin{figure*}[t]
    \centering
    \includegraphics[width=0.98\textwidth]{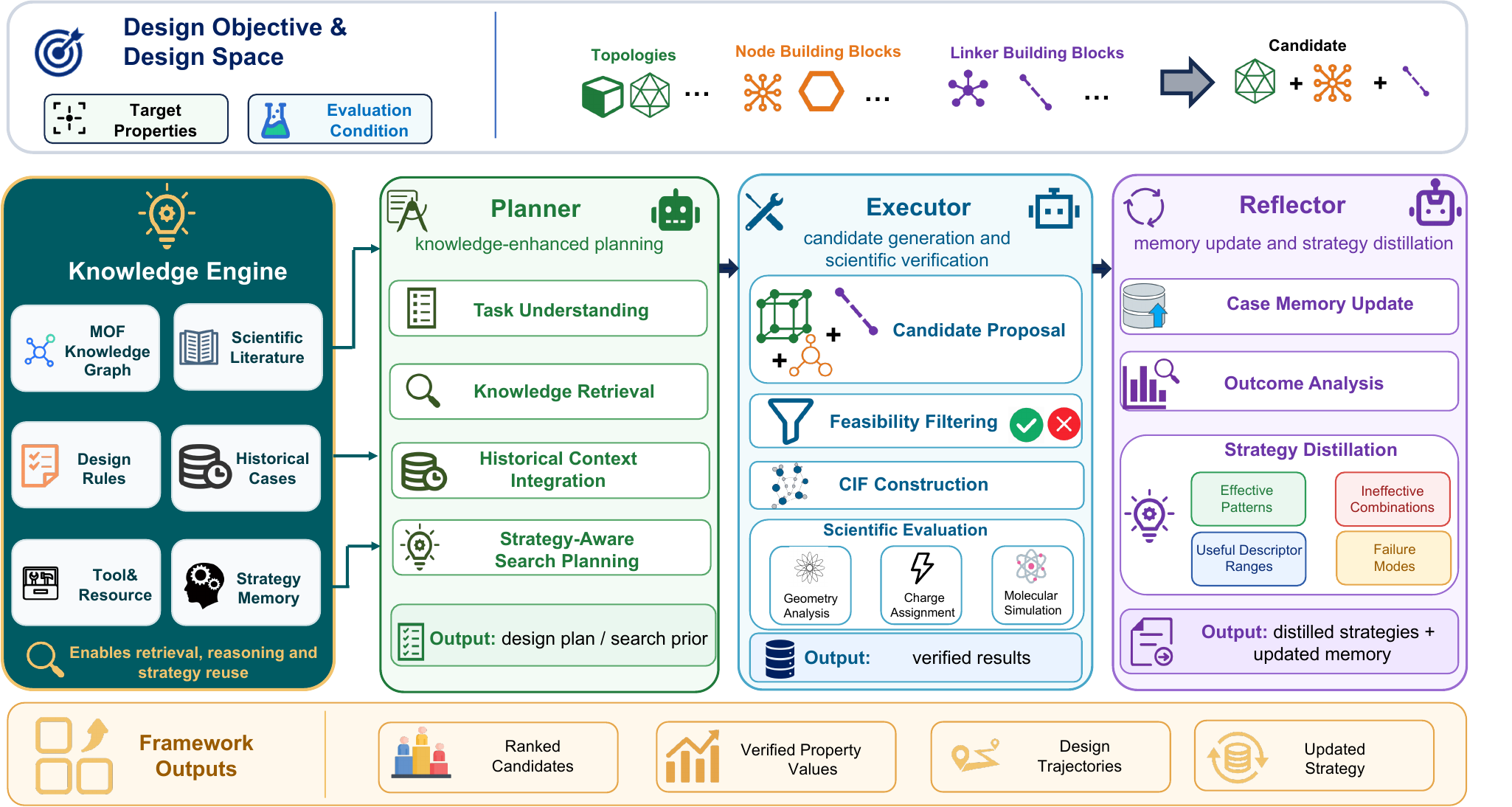}
    \caption{
    Overview of \OURS{}, a knowledge-enhanced self-evolving multi-agent framework for MOF inverse design.
    Given a target property and evaluation condition, the Planning Agent retrieves MOF-specific knowledge and design strategies to formulate a search prior over the reticular design space.
    The Executor Agent instantiates this prior into topology--node--linker candidates, constructs CIF structures with PorMake, and obtains verified property values through external scientific tools.
    The Reflection Agent stores evaluated cases, analyzes success and failure patterns, and distills reusable strategies that are fed back to improve subsequent design rounds.
    }
    \label{fig:framework}
\end{figure*}

\subsection{Problem Formulation}

We formulate target-oriented MOF inverse design as conditional
generation over a structured reticular design space $\mathcal{A}$.
The generative model (i.e., LLM) is tasked with predicting a discrete
specification tuple $a \in \mathcal{A}$, defined by
\begin{equation}
a =
\left(
g,\mathbf{n}_g,\mathbf{l}_g,\eta
\right),
\quad
g\in\mathcal{G},
\quad
\mathbf{n}_g\in\mathcal{N}^{m_g},
\quad
\mathbf{l}_g\in\mathcal{L}^{e_g},
\end{equation}
where $\mathcal{G}$, $\mathcal{N}$, and $\mathcal{L}$ represent the
predefined vocabulary sets of topologies, node building blocks, and
linker building blocks, respectively. Here, $m_g$ and $e_g$ denote
the numbers of node and edge slots required by topology $g$, while
$\mathbf{n}_g$ and $\mathbf{l}_g$ specify the corresponding compatible
building-block assignments. The parameter $\eta$ captures optional
task-specific design annotations, such as functional-group preferences
or topology-filtering constraints. Together, these components define
a combinatorial design space containing on the order of $10^{14}$
constructible MOF candidates~\cite{leeComputationalScreeningTrillions2021},
making exhaustive enumeration and evaluation computationally infeasible.

The generation process is contextualized by a specific design task $\mathcal{T}=(o,c)$, where the objective $o$ specifies the target property to be optimized (e.g., gas adsorption capacity or pore-geometry descriptors), and the condition $c$ defines the explicit operational environments (e.g., pressure and temperature settings). Conditioned on $\mathcal{T}$, the LLM proposes a design configuration
$a$. To ensure rule-level constructibility within the executable
reticular design space, the proposed configuration must satisfy the
assembly constraints indicated by a validity function $\phi(a)=1$. Executable specifications are then materialized as explicit 3D
crystal structures in CIF format using
PorMake~\citep{leeComputationalScreeningTrillions2021}: 
\begin{equation}
x = \textsc{PorMake}(a).
\end{equation}
The instantiated structure $x$ is then evaluated by the
task-specific scientific pipeline:
\begin{equation}
y = \textsc{Eval}(x; o, c), \label{eq:evaluation}
\end{equation}
where $\textsc{Eval}(\cdot)$ encapsulates external domain-specific
scientific tools, such as geometric analyzers and molecular
simulators. It returns a scalar performance score $y$, together with
auxiliary descriptors and simulation logs that guide subsequent
iterations.

The objective is to identify the valid configuration $a^*$ that
maximizes the evaluation score under the specified task:
\begin{equation}
a^* = \mathop{\arg\max}_{a \in \mathcal{A},\ \phi(a)=1} \textsc{Eval}(\textsc{PorMake}(a); o, c).
\end{equation}
This formulation defines MOF inverse design as structured,
constrained optimization over topology--building-block combinations.

\subsection{Framework Overview}

\OURS{} combines a shared Knowledge Engine with Planner, Executor,
and Reflector agents (Figure~\ref{fig:framework}). Given a task
$\mathcal{T}$, the Planner forms a condition-specific search prior
from retrieved knowledge and experience; the Executor constructs and
evaluates candidates; and the Reflector converts successful,
low-performing, and failed outcomes into strategies for later rounds.

The framework is built around two coupled mechanisms. First, it uses
explicit MOF-specific knowledge to guide design planning, ensuring that
candidate generation is informed by property-relevant structural
features and task-specific constraints. Second, it maintains a
historical design memory and distills task-relevant strategies from
accumulated simulation experience, enabling the agent to learn from
both successful and failed design attempts and progressively improve
both what to explore and how to explore it.
The complete knowledge-enhanced and self-evolving search procedure is
summarized in Algorithm~\ref{alg:ours}.

\subsection{Knowledge Engine}

The Knowledge Engine provides the shared information substrate for
planning, candidate construction, evaluation, and reflection. It
integrates a structured MOF knowledge graph (KG), literature-derived
mechanisms, executable design rules, scientific-tool descriptions,
historical design cases, and previously distilled strategies. These
sources jointly support task-specific evidence retrieval, feasibility
checking, property verification, and strategy reuse.

The KG organizes 2,404 topologies, 648 node building blocks (NBBs),
and 219 edge building blocks (EBBs), together with their structural
and chemical attributes. Topologies are described by their node and
edge types and coordination requirements, while NBBs and EBBs are
associated with composition, functional groups, coordination
environments, and geometric features. This representation grounds
retrieved evidence in components that are directly available to the
PorMake structure constructor. The main entity types and their
relationships in the KG are illustrated in Figure~\ref{fig:KG} in
Appendix~\ref{app:knowledge_engine}.

The remaining knowledge sources complement this component-level
representation. Literature records capture reported
structure--property relationships and adsorption mechanisms,
including effects associated with pore environments, functional
groups, metal sites, and operating conditions. Design rules encode
executable constraints such as topology--building-block compatibility,
coordination-number matching, composition requirements, and structure
size limits. Tool descriptions specify the available operations for
structure construction, geometric characterization, charge assignment,
and molecular simulation.

During search, the KG is augmented with structured empirical records
generated by \OURS{}. Each attempted candidate is added to the KG and
linked to its topology, NBBs, EBBs, evaluation condition, available
descriptors, verified target value, and diagnostic outcome. Construction
and evaluation failures are also written back to the KG as diagnostic
records linked to the corresponding candidate specifications.

Historical cases retain candidate-level evidence, whereas strategy
memory stores reusable lessons distilled from multiple cases, such as
promising component combinations, ineffective patterns, useful
descriptor ranges, and recurrent failure modes. Keeping cases and
strategies separate prevents a distilled recommendation from being
treated as a measured result.

The Knowledge Engine does not directly rank or select the final
candidate. Instead, it supplies traceable evidence to the Planner,
which converts retrieved domain knowledge and accumulated experience
into a task-specific search prior. After each round, newly constructed
structures, verified properties, auxiliary descriptors, and failure
records are written back to the KG and linked to their corresponding
component entities. Subsequent rounds can therefore retrieve stable
domain knowledge together with tool-verified empirical evidence from
previous search rounds.

\begin{algorithm}[t]
\caption{Knowledge-Enhanced Self-Evolving MOF Agent}
\label{alg:ours}
\small
\begin{algorithmic}[1]

\Require Design task $\mathcal{T}=(o,c)$; topology set $\mathcal{G}$;
node set $\mathcal{N}$; linker set $\mathcal{L}$; Knowledge Engine
$\mathcal{K}$; external scientific tools; number of rounds $R$;
batch size $n$

\Ensure Ranked MOF candidates, verified scores, and design trajectories

\State Initialize memory $\mathcal{M}_0 \gets \emptyset$,
strategy set $\mathcal{S}_0^{\mathcal{T}} \gets \emptyset$,
feedback $\mathcal{H}_0 \gets \emptyset$, and evaluated set
$\mathcal{D}_0 \gets \emptyset$

\For{$r=1$ to $R$}

\State $\mathcal{K}_r \gets
\textsc{Retrieve}
\left(
\mathcal{T},
\mathcal{S}_{r-1}^{\mathcal{T}},
\mathcal{H}_{r-1},
\mathcal{K}
\right)$

\State $\mathcal{C}_r \gets
\left(
\mathcal{K}_r,
\mathcal{S}_{r-1}^{\mathcal{T}},
\mathcal{H}_{r-1}
\right)$

\State $\pi_r \gets
\textsc{Plan}
\left(
\mathcal{T},
\mathcal{C}_r
\right)$

\State $\mathcal{P}_r \gets
\textsc{Search}
\left(
\pi_r,
\mathcal{G},
\mathcal{N},
\mathcal{L}
\right)$

\State $\mathcal{P}_r^{+} \gets
\left\{
a \in \mathcal{P}_r
\mid
\phi(a)=1
\right\}$

\State $q_r \gets
\textsc{Prioritize}
\left(
\mathcal{P}_r^{+},
\mathcal{K}_r,
\mathcal{S}_{r-1}^{\mathcal{T}},
\mathcal{M}_{r-1}
\right)$

\State $\mathcal{A}_r \gets
\textsc{DiversitySelect}
\left(
\mathcal{P}_r^{+},
q_r,
n
\right)$

\State $\mathcal{X}_r \gets
\left\{
\textsc{PorMake}(a)
\mid
a \in \mathcal{A}_r
\right\}$

\State $(\mathcal{Y}_r,\mathcal{E}_r) \gets
\textsc{Eval}
\left(
\mathcal{X}_r;o,c
\right)$

\State
$\begin{aligned}
\mathcal{D}_r \gets {}&
\mathcal{D}_{r-1}
\cup
\bigl\{
(a,x_a,y_{x_a})
\;\big|\;
a\in\mathcal{A}_r, \\
& x_a=\textsc{PorMake}(a)\in\mathcal{X}_r,\;
y_{x_a}\in\mathcal{Y}_r
\bigr\}
\end{aligned}$

\State $\mathcal{M}_r \gets
\textsc{Store}
\left(
\mathcal{M}_{r-1},
\mathcal{A}_r,
\mathcal{X}_r,
\mathcal{Y}_r,
\mathcal{E}_r
\right)$

\State $\mathcal{H}_r \gets
\textsc{Reflect}
\left(
\mathcal{T},
\mathcal{M}_r,
\mathcal{S}_{r-1}^{\mathcal{T}}
\right)$

\State $\mathcal{S}_r^{\mathcal{T}} \gets
\textsc{DistillStrategy}
\left(
\mathcal{T},
\mathcal{M}_r,
\mathcal{H}_r
\right)$

\State $\mathcal{K} \gets
\textsc{WriteBack}
\left(
\mathcal{K},
\mathcal{X}_r,
\mathcal{Y}_r,
\mathcal{E}_r
\right)$

\EndFor

\State \Return Top-ranked candidates from $\mathcal{D}_R$ and their
design trajectories

\end{algorithmic}
\end{algorithm}

\subsection{Structured Knowledge-Enhanced Planning}

A central design principle of \OURS{} is to make MOF generation explicitly
knowledge-guided while preserving systematic exploration of the reticular
design space. MOF properties emerge from coupled interactions among topology,
node chemistry, linker functionality, pore geometry, and related factors.
Such interactions are difficult to recover reliably from the parametric
knowledge of a language model alone. Therefore, before proposing candidates
at each round, \OURS{} constructs a task-specific planning context by combining
external scientific evidence, condition-relevant historical experience, and
the current search strategy.

For the inverse-design task $\mathcal{T}=(o,c)$ defined above, at round $r$, the
agent identifies the evidence required for the current task and retrieves it
from the Knowledge Engine. The retrieved information includes
literature-derived mechanisms, structured component attributes, construction
rules, and material-level observations accumulated in previous rounds.

The literature provides mechanism-level guidance regarding the chemical and
structural factors that may govern the target property, such as favorable pore
environments, functional-group effects, or metal-site characteristics. The
knowledge graph grounds these principles in concrete topology, node-building-block, and linker-building-block entities whose attributes are consistent with
the identified mechanisms. It also retrieves structurally or chemically
related alternatives, allowing the same design principle to be instantiated
through multiple reticular components.

Such expansion remains directed by the retrieved mechanism rather than by
generic similarity alone. Topologies are related through their connectivity
and coordination characteristics, whereas nodes and linkers are expanded using
their corresponding coordination, compositional, and functional attributes.

The Planner further retrieves the task-relevant strategy distilled from
previously verified rounds. The resulting planning context is
\begin{equation}
\mathcal{C}_r =
\left(
\mathcal{K}_r,
\mathcal{S}_{r-1}^{\mathcal{T}},
\mathcal{H}_{r-1}
\right),
\end{equation}
where $\mathcal{K}_r$ denotes the retrieved evidence,
$\mathcal{S}_{r-1}^{\mathcal{T}}$ denotes the current task-specific strategy,
and $\mathcal{H}_{r-1}$ denotes the latest evaluation feedback. The strategy
preserves patterns supported by verified performance, suppresses ineffective
or risky combinations, and redirects the search when empirical observations
contradict the initial scientific prior.

The combined context is then translated into an actionable design prior:
\begin{equation}
\pi_r =
\textsc{Plan}
\left(
\mathcal{T},\mathcal{C}_r
\right).
\end{equation}
The prior specifies the structural and chemical patterns to be promoted or
discouraged and balances four complementary search behaviors: exploiting
mechanism-supported components, reusing successful historical patterns,
expanding toward related reticular neighborhoods, and exploring previously
untested regions. 

Candidate specifications are then composed from the resulting component pools
and filtered by basic construction constraints. Feasible candidates are
prioritized according to their evidence support, strategy consistency,
historical performance, combination-level interactions, and accumulated risk.
The final batch is selected by jointly considering priority and reticular
diversity:
\begin{equation}
\mathcal{A}_r =
\textsc{DiversitySelect}
\left(
\mathcal{P}_r^{+},q_r,n
\right),
\end{equation}
where $\mathcal{P}_r^{+}$ is the feasible candidate pool, $q_r$ is the
evidence and strategy-conditioned priority, and $n$ is the round-level design
budget. Diversity control prevents excessive concentration on a small number
of components, allowing knowledge to guide the search without reducing
discovery to the deterministic retrieval of previously known materials.

\subsection{Tool-Grounded Candidate Construction and Evaluation}

The planning stage produces a final batch of feasible and prioritized design
specifications $\mathcal{A}_r$. Each specification describes a
topology--building-block combination together with optional task-specific
annotations and its supporting design rationale. Then the selected specifications
can be directly submitted to downstream structure-construction tools.

Each specification is materialized into an explicit MOF crystal structure
using PorMake:
\begin{equation}
\mathcal{X}_r =
\left\{
x_a=\textsc{PorMake}(a)
\;\middle|\;
a\in\mathcal{A}_r\;
\right\},
\end{equation}
where $\mathcal{X}_r$ denotes the successfully constructed CIF structures.

The generated structures are subsequently evaluated by task-specific
scientific tools under objective $o$ and condition $c$:
\begin{equation}
\left(
y_x,\mathbf{d}_x,e_x
\right)
=
\textsc{Eval}(x;o,c),
\qquad x\in\mathcal{X}_r,
\end{equation}
where $y_x$ is the verified target-property value, $\mathbf{d}_x$ contains
auxiliary structural or simulation descriptors, and $e_x$ records the
corresponding diagnostic information. The round-level evaluation results are
collected as
\begin{equation}
\mathcal{Y}_r =
\left\{
y_x \mid x\in\mathcal{X}_r
\right\},
\qquad
\mathcal{E}_r =
\left\{
(\mathbf{d}_x,e_x) \mid x\in\mathcal{X}_r
\right\}.
\end{equation}

In addition to successful evaluations, \OURS{} records specifications that
fail during structure construction or subsequent scientific evaluation.
Such evidence includes construction failures, invalid structures, missing
outputs, and simulation errors. These unsuccessful outcomes remain informative
and are retained as negative evidence for subsequent strategy refinement.

This tool-grounded evaluation is essential for \OURS{}. The LLM does not
directly determine whether a Metal-Organic Framework is high-performing. Instead, candidate quality
is established by external domain tools, while the agent uses verified
properties and diagnostic evidence to refine subsequent design decisions.

\subsection{Self-Evolving Memory and Strategy Distillation}

The second core component of \OURS{} is the self-evolving memory--strategy mechanism.
Instead of treating each round as an independent generation batch, the agent stores verified outcomes as historical memory and distills them into task-relevant design strategies.
This distinction is important: memory preserves case-level evidence, while strategies summarize actionable lessons for future search.

After each round, \OURS{} stores both positive and negative evidence.
Positive evidence includes high-performing candidates, their topology--building-block combinations, and design rationales.
Negative evidence includes low-performing candidates, incompatible combinations, invalid structures, failed evaluations, and repeated unproductive patterns.
These records are summarized into compact memory entries rather than stored only as raw logs.
A memory entry can be written as
\begin{equation}
h = (a,x,y,\epsilon),
\end{equation}
where $a$ is the design specification, $x$ is the generated CIF structure, $y$ is the verified target value, and $\epsilon$ denotes auxiliary evidence or failure information.

After evaluation, \OURS{} stores the round outcomes as case-level
memory:
\begin{equation}
\mathcal{M}_r =
\textsc{Store}
\left(
\mathcal{M}_{r-1},
\mathcal{A}_r,
\mathcal{X}_r,
\mathcal{Y}_r,
\mathcal{E}_r
\right).
\end{equation}
The agent then distills updated task-relevant strategies from the
memory and reflection results:
\begin{equation}
\mathcal{S}_r^{\mathcal{T}}
=
\textsc{DistillStrategy}
\left(
\mathcal{T},
\mathcal{M}_r,
\mathcal{H}_r
\right).
\end{equation}
These strategies are used in the next round to form $\mathcal{C}_{r+1}$ and guide the next design prior $\pi_{r+1}$.

From the updated memory $\mathcal{M}_r$, the agent distills a task-relevant strategy set $\mathcal{S}_r^{\mathcal{T}}$.
The strategy set summarizes reusable design lessons, including which topology--building-block patterns should be promoted, which combinations should be avoided, which property-relevant features are associated with high or low performance, and which failure modes should be treated as risks.
These distilled strategies are then used as part of the next planning context and influence the next design prior $\pi_{r+1}$.

The self-evolving mechanism also reduces unsupported LLM reasoning.
A design rule is not strengthened merely because it sounds chemically plausible; it becomes more influential only when supported by verified candidate performance.
Conversely, a plausible but repeatedly ineffective strategy can be weakened or recorded as a risk pattern.
This enables \OURS{} to accumulate task-specific design experience over time and refine MOF discovery through evidence rather than language-only speculation.

\section{Experiments}

We evaluate \OURS{} on three gas-adsorption inverse-design tasks. The experiments address three questions: (i) whether \OURS{} discovers high-performing candidates across adsorption conditions; (ii) whether it uses finite proposal budgets more effectively than existing baselines; and (iii) how knowledge enhancement and self-evolving feedback contribute to its performance.

\subsection{Experimental Setup}

\paragraph{Tasks.} We consider three single-component adsorption tasks: CO$_2$ at 298 K and 0.15 bar, CO$_2$ at 298 K and 0.5 bar, and H$_2$ at 77 K and 2 bar. All tasks maximize absolute adsorption uptake, reported in mol\,kg$^{-1}$. These conditions follow the released task-specific settings of the corresponding generative baselines, allowing direct comparison without extrapolating them to unsupported operating conditions.
All methods are allocated the same budget of 2,000 candidate
proposals. Each proposal consumes one budget slot regardless of
whether structure construction or downstream scientific evaluation
succeeds.

\paragraph{Baselines.} We compare \OURS{} with Random Search and task-aligned MOF generators. Random Search samples from the same PorMake design space as \OURS{} and serves as a controlled reference under all three conditions. We use MOFDiff\cite{fuMOFDIFFCOARSEGRAINEDDIFFUSION2024} for CO$_2$ adsorption at 298 K and 0.15 bar, and EGMOF \cite{hanEGMOFEfficientGeneration} for CO$_2$ adsorption at 298 K and 0.5 bar and H$_2$ adsorption at 77 K and 2 bar. MOFDiff retains its native generative space, whereas EGMOF uses its
native conditional generation procedure to generate CIF structures
within the PorMake-defined design space. The exported structures from
both generators are independently evaluated under the same
task-specific scientific protocol. We additionally include a genetic algorithm (GA) operating over the
same topology--node--linker design space as Random Search and
\OURS{}. GA uses the same 2,000-proposal budget and the same
construction and downstream evaluation workflow.

\begin{table}[t]
\centering

\caption{
Main results under baseline-aligned adsorption conditions.
All methods use the same budget of 2,000 candidate proposals.
Each proposal consumes one budget slot regardless of whether
construction or downstream evaluation succeeds.
Best, T10, and T50 denote the best candidate and the mean performance
of the top 10 and top 50 successfully evaluated candidates,
respectively.
H90 and H95 denote the absolute numbers of successfully evaluated
candidates whose adsorption values meet or exceed the 90th and 95th percentile
thresholds of the corresponding Random Search pool.
Thus, H90 and H95 measure the yield of high-performing candidates
under an identical proposal budget.
All metrics are higher-is-better.
The best result is \textbf{bolded}, and the second-best result is
\underline{underlined}.
}
\label{tab:main_results}

\begin{tabular*}{\columnwidth}{
    @{\extracolsep{\fill}}
    lccccc
    @{}
}
\toprule
\textbf{Method}
& \textbf{Best}
& \textbf{T10}
& \textbf{T50}
& \textbf{H90}
& \textbf{H95} \\
\midrule

\rowcolor{conditionrow}
\multicolumn{6}{c}{
\textit{CO$_2$ adsorption at 298 K and 0.15 bar}
} \\

Random Search
& 9.151
& 7.333
& 5.226
& 194
& 97 \\

MOFDiff
& \best{11.283}
& \second{9.360}
& 7.374
& 389
& 258 \\

GA
& 8.499
& 8.449
& \best{8.248}
& \best{950}
& \best{798} \\

\textbf{\OURS{}}
& \second{10.612}
& \best{9.600}
& \second{8.141}
& \second{849}
& \second{671} \\

\midrule

\rowcolor{conditionrow}
\multicolumn{6}{c}{
\textit{CO$_2$ adsorption at 298 K and 0.5 bar}
} \\

Random Search
& \second{9.957}
& 8.673
& 6.991
& 190
& 95 \\

EGMOF
& 9.600
& 8.773
& 7.931
& 586
& 339 \\

GA
& 9.871
& \second{9.819}
& \second{9.586}
& \best{883}
& \second{691} \\

\textbf{\OURS{}}
& \best{15.077}
& \best{12.772}
& \best{10.906}
& \second{876}
& \best{708} \\

\midrule

\rowcolor{conditionrow}
\multicolumn{6}{c}{
\textit{H$_2$ adsorption at 77 K and 2 bar}
} \\

Random Search
& 22.482
& 21.112
& 18.124
& 186
& 93 \\

EGMOF
& 23.323
& 22.012
& 20.529
& \second{894}
& 616 \\

GA
& \second{27.891}
& \second{27.028}
& \second{25.325}
& 881
& \second{733} \\

\textbf{\OURS{}}
& \best{29.876}
& \best{29.642}
& \best{28.834}
& \best{1324}
& \best{1207} \\

\bottomrule
\end{tabular*}
\end{table}

\providecommand{\best}[1]{\textbf{#1}}
\providecommand{\second}[1]{\underline{#1}}
\definecolor{taskblue}{HTML}{EAF1FA}

\begin{table}[t]
\centering
\footnotesize
\renewcommand{\arraystretch}{1.06}
\setlength{\tabcolsep}{1.8pt}

\caption{
Budget sensitivity under proposal budgets
$B\in\{200,500,1000\}$.
Best and T10 denote the best candidate and the mean of the top
10 candidates.
The best and second-best results are shown in bold and underline,
respectively.
}
\label{tab:budget_sensitivity}

\begin{tabular*}{\columnwidth}{
    @{\extracolsep{\fill}}
    l
    *{6}{c}
    @{}
}
\toprule
\textbf{Method}
& \multicolumn{2}{c}{$B=200$}
& \multicolumn{2}{c}{$B=500$}
& \multicolumn{2}{c}{$B=1000$} \\
\cmidrule(lr){2-3}
\cmidrule(lr){4-5}
\cmidrule(lr){6-7}
& \textbf{Best} & \textbf{T10}
& \textbf{Best} & \textbf{T10}
& \textbf{Best} & \textbf{T10} \\
\midrule

\rowcolor{taskblue}
\multicolumn{7}{c}{
\textit{CO$_2$ adsorption at 298 K and 0.15 bar}
} \\

Random Search
& \second{7.295} & \second{4.711}
& 7.311 & 5.904
& 7.311 & 6.249 \\

MOFDiff
& \best{8.720} & \best{6.644}
& \best{8.720} & \best{7.604}
& \best{9.536} & \best{8.369} \\

GA
& 5.573 & 4.626
& \second{8.321} & \second{7.277}
& 8.499 & \second{8.203} \\

\textbf{\OURS{}}
& 7.051 & 3.464
& 7.051 & 5.230
& \second{8.701} & 7.164 \\

\midrule

\rowcolor{taskblue}
\multicolumn{7}{c}{
\textit{CO$_2$ adsorption at 298 K and 0.5 bar}
} \\

Random Search
& 8.941 & 6.235
& 8.941 & 7.322
& 8.941 & 7.865 \\

EGMOF
& 8.473 & \best{7.240}
& \second{9.600} & \second{8.283}
& 9.600 & 8.459 \\

GA
& \second{9.238} & \second{6.576}
& 9.364 & \best{9.000}
& \second{9.871} & \second{9.452} \\

\textbf{\OURS{}}
& \best{10.016} & 5.421
& \best{15.077} & 8.109
& \best{15.077} & \best{9.678} \\

\midrule

\rowcolor{taskblue}
\multicolumn{7}{c}{
\textit{H$_2$ adsorption at 77 K and 2 bar}
} \\

Random Search
& \best{21.507} & 17.406
& 21.507 & 18.827
& 22.482 & 20.561 \\

EGMOF
& 20.935 & \second{19.681}
& \best{23.323} & \second{20.913}
& \second{23.323} & 21.672 \\

GA
& 17.132 & 16.515
& 20.144 & 19.469
& 23.053 & \second{22.277} \\

\textbf{\OURS{}}
& \second{21.202} & \best{20.640}
& \second{22.656} & \best{21.752}
& \best{29.099} & \best{27.570} \\

\bottomrule
\end{tabular*}
\end{table}

\paragraph{Evaluation metrics.}
We report Best, Top-10 mean (T10), and Top-50 mean (T50) to measure
the highest-performing candidate and the quality of the top-ranked
candidate set. Let $\tau_{90}$ and $\tau_{95}$ denote the 90th and
95th percentile adsorption values of the corresponding Random Search
pool. H90 and H95 denote the absolute numbers of successfully
evaluated candidates whose adsorption values meet or exceed $\tau_{90}$ and
$\tau_{95}$, respectively. Because all methods use the same proposal
budget, these metrics measure the yield of high-performing candidates
while also accounting for failures during structure construction and
scientific evaluation. All metrics are higher-is-better.

Detailed task definitions, baseline configurations, proposal
accounting, and fairness controls are provided in
Appendix~\ref{app:experimental_protocol}. The complete \OURS{}
configuration and scientific evaluation workflow are described in
Appendices~\ref{app:agent_configuration}
and~\ref{app:scientific_protocol}, respectively.

\subsection{Main Results}

Table~\ref{tab:main_results} compares the final candidate pools under
the same budget of 2,000 proposals. For CO$_2$ adsorption at 298~K
and 0.15~bar, MOFDiff obtains the highest Best value of
11.283~mol\,kg$^{-1}$, whereas \OURS{} achieves the highest T10 of
9.600~mol\,kg$^{-1}$. GA leads T50, H90, and H95, producing 950 and
798 candidates that meet or exceed the two Random Search thresholds,
compared with 849 and 671 for \OURS{}. Thus, \OURS{} identifies a
strong top-ranked candidate set under this condition, although it
does not dominate all metrics.

For CO$_2$ adsorption at 298~K and 0.5~bar, \OURS{} leads Best, T10,
T50, and H95, reaching a Best value of 15.077~mol\,kg$^{-1}$ and an
H95 count of 708. GA obtains only a slightly higher H90 count than
\OURS{} (883 versus 876), indicating that the advantage of \OURS{}
extends beyond a single exceptional candidate to the broader
high-performing set.

For H$_2$ adsorption at 77~K and 2~bar, \OURS{} achieves the
strongest performance across all reported metrics. Its Best, T10,
and T50 reach 29.876, 29.642, and 28.834~mol\,kg$^{-1}$,
respectively, while its H90 and H95 counts reach 1,324 and 1,207.
The simultaneous gains in top-ranked quality and hit counts show that
\OURS{} consistently directs more proposals toward high-performing
regions.

Overall, \OURS{} shows its clearest advantages on the 0.5-bar CO$_2$
and H$_2$ tasks while remaining competitive with MOFDiff and GA under
low-pressure CO$_2$ adsorption. These results demonstrate that
combining explicit scientific knowledge with outcome-conditioned
self-evolution improves both the quality and yield of discovered
candidates under a fixed proposal budget.

\subsection{Limited-Budget Search Efficiency}

For CO$_2$ adsorption at 298~K and 0.15~bar, MOFDiff consistently leads both metrics in Table~\ref{tab:budget_sensitivity}, although \OURS{} achieves the second-highest Best at $B=1000$. For the 0.5-bar CO$_2$ task, \OURS{} identifies the highest-performing individual candidate at every reported budget and achieves the highest T10 at $B=1000$. For H$_2$ adsorption, \OURS{} leads T10 at every reported budget and leads both Best and T10 at $B=1000$. The results on the 0.5-bar CO$_2$ and H$_2$ tasks demonstrate that \OURS{} accelerates the discovery of high-performing candidates under limited proposal budgets, identifying strong individual candidates and high-quality top-ranked sets using only a fraction of the full 2,000-proposal budget.

\begin{table}[t]
\centering
\footnotesize
\renewcommand{\arraystretch}{1.06}
\setlength{\tabcolsep}{2.6pt}

\caption{Ablation study under limited proposal budgets for CO$_2$
adsorption at 298~K and 0.15~bar.
Best@$B$ measures discovery ability, whereas T$k$@$B$ denotes the
mean performance of the top-$k$ candidates within the first $B$ candidate proposals. 
All metrics are higher-is-better.
The best result is \textbf{bolded}, and the second-best result is
\underline{underlined}.}
\label{tab:ablation}

\begin{tabular}{@{}lcccc@{}}
\toprule
\textbf{Variant}
& \textbf{Best@200}
& \textbf{Best@500}
& \textbf{T5@500}
& \textbf{T10@500} \\
\midrule

w/o Both
& 4.998
& 5.022
& 4.591
& 4.148 \\

w/o Knowledge
& \second{5.427}
& 6.988
& \second{5.551}
& \second{4.807} \\

w/o Self-Evolving
& 4.080
& \second{6.997}
& 4.684
& 4.160 \\

\textbf{\OURS{}}
& \best{7.051}
& \best{7.051}
& \best{6.373}
& \best{5.230} \\

\bottomrule
\end{tabular}
\end{table}

\subsection{Ablation Studies}

Table~\ref{tab:ablation} further clarifies the roles of knowledge
enhancement and self-evolving strategy updates. The full model achieves
the highest Best@200, Best@500, T5@500, and T10@500 values. In
particular, its advantage in T5@500 and T10@500 indicates that the
combination of the two components improves the quality of the broader
top-ranked candidate set rather than only the best individual candidate.

The variant without knowledge enhancement improves from Best@200 to
Best@500 as evaluation feedback accumulates, showing that self-evolving
updates remain useful without external knowledge. The variant without
self-evolving updates also improves its Best value as the budget
increases, but its T5@500 and T10@500 remain below those of the full
model. Removing both components produces the lowest Best@500, T5@500,
and T10@500 values.

These observations reveal a complementary mechanism. Knowledge
enhancement supplies scientifically informed priors that improve the
quality of the explored region, whereas self-evolving feedback converts
evaluation outcomes into increasingly effective search strategies.
Their combination is therefore necessary not only for strong initial
performance, but also for sustained improvement under a limited
evaluation budget.

\subsection{Metal Distribution Analysis}
\label{sec:metal_distribution}

\begin{figure}[t]
    \centering
    \includegraphics[width=\columnwidth]{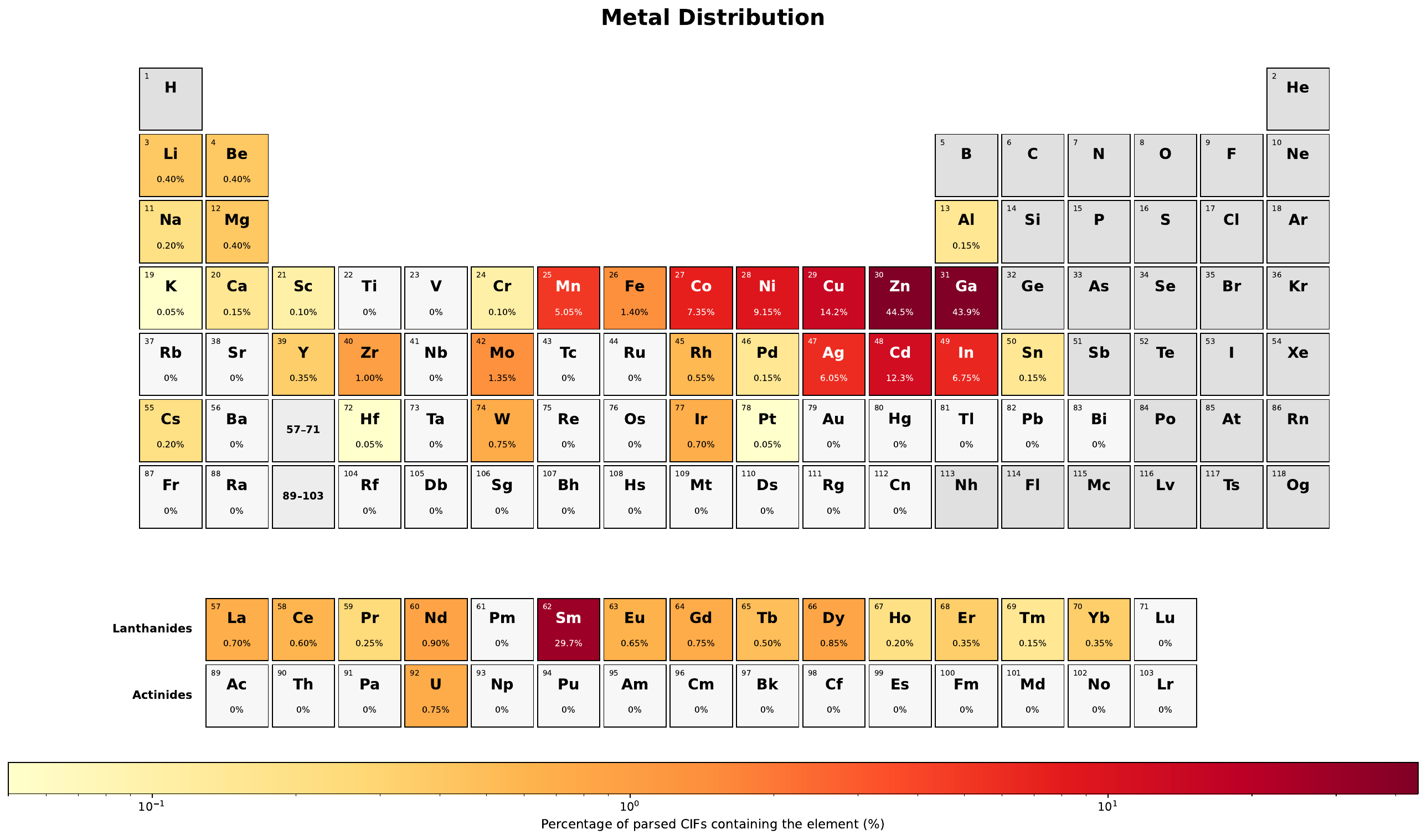}
    \caption{Metal-element distribution of CIF structures proposed by
    \OURS{} for CO$_2$ adsorption at 298~K and 0.15~bar. Each value denotes
    the percentage of successfully parsed CIFs containing the corresponding
    element.}
    \label{fig:metal_distribution_co2_015}
\end{figure}

To examine whether the retrieved mechanism knowledge influences the search
direction, we analyze the metal-element distribution of the CIF structures
proposed by \OURS{} for CO$_2$ adsorption at 298~K and 0.15~bar.
As shown in Figure~\ref{fig:metal_distribution_co2_015}, Zn, Ga, and Sm are
the most frequently represented elements, while several transition-metal and
lanthanide elements are also explored.

The literature-derived mechanisms favor metal environments associated with
stronger framework--CO$_2$ interactions under low-pressure conditions.
The resulting non-uniform distribution suggests that this knowledge
effectively guides the search toward corresponding metal-containing building
blocks, while the lower-frequency elements preserve broader chemical
exploration. This result reflects the directional effect of explicit
mechanism knowledge on candidate selection rather than the independent
contribution of any individual metal.

\subsection{Structural Diversity Compared with a Generative Model}
\label{sec:diversity_comparison}

Following prior generative studies, novelty is commonly defined as the
fraction of generated structures absent from the training
set~\citep{fuMOFDIFFCOARSEGRAINEDDIFFUSION2024}. Because \OURS{} is not
trained on a dataset of MOF structures, this training-set-based novelty
metric is not directly applicable. We therefore focus on structural
diversity within the executable design space.

Both \OURS{} and EGMOF construct candidates within the PorMake design
space~\citep{hanEGMOFEfficientGeneration}. We compare their structural
diversity on the CO$_2$ adsorption task at 298~K and 0.5~bar through
the numbers of distinct topologies, node building blocks (NBBs), and
edge building blocks (EBBs) appearing in the generated CIFs. We report
these statistics for the full evaluated candidate pools and for the
high-performing subsets whose adsorption values meet or exceed the
90th- and 95th-percentile thresholds of the Random Search pool for the
same task.

\begin{table}[t]
\centering
\footnotesize
\renewcommand{\arraystretch}{1.08}
\setlength{\tabcolsep}{2.2pt}

\caption{Structural-component diversity of CIFs generated by EGMOF and
\OURS{} for CO$_2$ adsorption at 298~K and 0.5~bar. The entries report
the numbers of distinct topologies, node building blocks (NBBs), and
edge building blocks (EBBs) in the full evaluated candidate pools and
in the subsets meeting or exceeding the 90th- and 95th-percentile
thresholds of the corresponding Random Search pool. For each component
and subset, the larger value is \textbf{bolded}.}
\label{tab:component_diversity}

\begin{tabular}{@{}lcccccc@{}}
\toprule
\textbf{Candidate subset}
& \multicolumn{3}{c}{\textbf{EGMOF}}
& \multicolumn{3}{c}{\textbf{\OURS{}}} \\
\cmidrule(lr){2-4}
\cmidrule(lr){5-7}
& \textbf{Topol.}
& \textbf{NBB}
& \textbf{EBB}
& \textbf{Topol.}
& \textbf{NBB}
& \textbf{EBB} \\
\midrule

All candidates
& 54
& 177
& 135
& \textbf{438}
& \textbf{535}
& \textbf{216} \\

Above 90th pct.
& 28
& 112
& 91
& \textbf{113}
& \textbf{126}
& \textbf{140} \\

Above 95th pct.
& 19
& \textbf{83}
& 69
& \textbf{80}
& 77
& \textbf{97} \\

\bottomrule
\end{tabular}
\end{table}

Table~\ref{tab:component_diversity} shows that \OURS{} explores
substantially more topologies, NBBs, and EBBs than EGMOF in the full
evaluated pool. This broader coverage is largely retained in the
high-performing subsets: \OURS{} contains more distinct topologies
and EBBs above both Random Search thresholds. The only exception is
NBB diversity above the 95th-percentile threshold, where EGMOF uses
83 distinct NBBs and \OURS{} uses 77.

Overall, these results indicate that the performance gains of \OURS{} do
not arise from repeatedly exploiting only a narrow set of topologies or
building blocks. Instead, its knowledge-guided and self-evolving search
maintains substantial structural diversity while identifying
high-performing candidates.

\section{Conclusion}

We presented \OURS{}, a knowledge-enhanced and self-evolving agent
framework for accelerated MOF inverse design. \OURS{} grounds candidate
planning in structured domain knowledge, validates proposals with
scientific tools, and converts evaluated outcomes into reusable
task-specific strategies. Across three CO$_2$ and H$_2$ adsorption
settings, \OURS{} achieves strong candidate-set quality and
high-performing yield, with its clearest advantages on the 0.5-bar
CO$_2$ and H$_2$ tasks. Ablations further show that knowledge
enhancement provides effective search direction, while self-evolving
feedback sustains improvement as evidence accumulates. Together, these
results demonstrate the effectiveness of knowledge-grounded,
outcome-driven closed-loop search for accelerated MOF discovery.

\section*{Limitations and Ethical Considerations}

The current implementation searches predefined PorMake topologies, nodes, and
linkers, which bounds the executable design space. However, because MOFs are
modular, the knowledge-enhanced and self-evolving mechanisms can in principle extend to other component libraries by replacing the corresponding
compatibility and tool interfaces. Our experiments optimize a single adsorption objective per task; extending
the framework to multi-objective settings remains future work. Finally, the knowledge graph provides explicit guidance mainly through
represented metals, functional groups, building blocks, and
structure--property associations. It cannot yet directly exploit knowledge of
higher-order, condition-dependent interactions, such as cooperative host--guest effects, which enter planning only indirectly
through simulation feedback. Enriching the knowledge graph with such
mechanistic evidence is a natural next step.

This work is computational and does not involve human participants or personal
data. Nevertheless, generated structures and simulated adsorption values
should be interpreted as hypotheses rather than evidence of synthesizability,
stability, safety, or practical environmental benefit. To reduce the risk of
unsupported chemical recommendations, \OURS{} restricts executable candidates
through component-compatibility rules and evaluates accepted structures using
external scientific tools. Human review and experimental validation remain
necessary before synthesis or deployment.

\section*{Generative AI Usage}

Generative AI was used in two roles. First, an LLM is an explicit component of
the proposed \OURS{} framework, as described in the method and appendix.
Second, generative AI tools assisted manuscript preparation only through
translation, spelling and grammar checking, and language polishing. They were
not used to fabricate experimental data, replace scientific simulations, or
select the reported results. The authors reviewed and verified all
AI-assisted content and take full responsibility for the manuscript.

\clearpage

\bibliographystyle{ACM-Reference-Format}
\bibliography{reference/MOF}

\clearpage

\appendix

\section*{Appendix}
\setcounter{table}{0}   
\setcounter{figure}{0}
\setcounter{section}{0}
\setcounter{equation}{0}
\renewcommand{\thetable}{A\arabic{table}}
\renewcommand{\thefigure}{A\arabic{figure}}
\renewcommand{\thesection}{\Alph{section}}  
\renewcommand{\theequation}{A\arabic{equation}}

\section{Experimental Tasks and Comparison Protocol}
\label{app:experimental_protocol}

\subsection{Task Definitions}

We evaluate \OURS{} on three single-component adsorption inverse-design
tasks: CO$_2$ adsorption at 298~K and 0.15~bar, CO$_2$ adsorption at 298~K
and 0.5~bar, and H$_2$ adsorption at 77~K and 2~bar. For every task, the
objective is to maximize absolute gravimetric uptake in mol\,kg$^{-1}$. The
adsorbate, temperature, pressure, loading definition, and scientific evaluator
are fixed before candidate generation. The language model and the internal
scores of the compared generators are not used as substitutes for the final
GCMC-evaluated uptake.
The three task configurations and their corresponding comparison
methods are summarized in Table~\ref{tab:app_task_configuration}.

\begin{table}[h]
\centering
\footnotesize
\renewcommand{\arraystretch}{1.08}
\setlength{\tabcolsep}{3.2pt}
\caption{Adsorption inverse-design tasks and task-aligned comparisons. All
target properties are absolute single-component adsorption uptakes.}
\label{tab:app_task_configuration}
\begin{tabularx}{\columnwidth}{@{}lccc>{\raggedright\arraybackslash}X@{}}
\toprule
\textbf{Task}
& \textbf{Gas}
& \textbf{$T$}
& \textbf{$P$}
& \textbf{Compared methods} \\
\midrule
CO$_2$-0.15 & CO$_2$ & 298 K & 0.15 bar
& Random, MOFDiff, GA, \OURS{} \\

CO$_2$-0.5 & CO$_2$ & 298 K & 0.5 bar
& Random, EGMOF, GA, \OURS{} \\

H$_2$-2 & H$_2$ & 77 K & 2 bar
& Random, EGMOF, GA, \OURS{} \\
\bottomrule
\end{tabularx}
\end{table}

The two CO$_2$ tasks share the same target definition and evaluation workflow
and differ only in pressure. They are treated as separate search tasks because
the structural features favored at different pressures need not be identical.
The H$_2$ task evaluates cryogenic storage at 2~bar using a task-specific H$_2$
simulation protocol.

\subsection{Baselines}
\label{app:candidate_sources}

The main comparison includes Random Search, MOFDiff, EGMOF, GA, and
\OURS{}. All methods are allocated the same task-specific proposal
budget. Random Search, GA, and \OURS{} operate in the PorMake design
space, while MOFDiff and EGMOF retain their native generation
representations. All successfully exported structures enter the same
task-specific scientific evaluation workflow. Table~\ref{tab:app_candidate_sources}
summarizes how the candidate pools are obtained and ordered.

\begin{table*}[t]
\centering
\footnotesize
\renewcommand{\arraystretch}{1.0}
\setlength{\tabcolsep}{4.0pt}
\caption{Candidate sources and ordering rules. All methods use the same
candidate-proposal budget. A proposal consumes one budget slot
regardless of whether it produces a valid CIF or successfully completes
the downstream evaluation. Candidate order is fixed before the common
GCMC values are observed.}
\label{tab:app_candidate_sources}
\begin{tabularx}{\textwidth}{@{}l>{\raggedright\arraybackslash}Xl>{\raggedright\arraybackslash}X@{}}
\toprule
\textbf{Method}
& \textbf{Candidate generation}
& \textbf{Generation target}
& \textbf{Ordering rule} \\
\midrule

Random Search
& Rule-compatible topology--node--linker combinations sampled from the same
PorMake library as \OURS{}
& 2,000 candidate proposals
& Original sampling order \\

MOFDiff
& Official implementation under the corresponding released CO$_2$
configuration; initial sampling size 2000 followed by the official
property-optimization procedure
& 2,000 candidate proposals
& Numeric order of the sample suffix among successfully exported CIFs \\

EGMOF
& Released task-specific conditional generator operated under its
native conditioning protocol
& 2,000 candidate proposals
& Original proposal order fixed before downstream scientific evaluation. Conditioning value in descending order, followed by original proposal
order within the same conditioning value \\

GA
& Constraint-aware evolutionary search over rule-compatible PorMake
topology--node--linker specifications
& 2,000 candidate proposals
& Recorded generation order across initialization and subsequent
genetic-search iterations \\

\OURS{}
& Knowledge-enhanced and self-evolving search over rule-compatible PorMake
specifications
& 2,000 candidate proposals
& Recorded execution order
\\

\bottomrule
\end{tabularx}
\end{table*}

\textit{Random Search} samples topology--node--linker specifications from the same
PorMake topology and building-block libraries used by \OURS{}. Samples must
satisfy the same topology-slot and coordination-number compatibility rules,
duplicate policy, and framework-size constraint. Random Search uses neither an
LLM nor the knowledge graph, literature evidence, historical outcomes,
reflection, or persistent strategy memory. It therefore provides a controlled
reference for candidate selection within the shared modular design space.

\textit{MOFDiff}~\citep{fuMOFDIFFCOARSEGRAINEDDIFFUSION2024} candidates are produced
using the official code under the released configuration corresponding to the
evaluated CO$_2$ condition. We set the initial sampling size to 2000 and
apply the official property-optimization procedure to obtain 2,000
CIF-generation proposals. Because not every proposal can be successfully
decoded and exported as a CIF structure, the resulting exported-CIF pool may
contain fewer than 2,000 structures. Only successfully exported CIFs enter the
common scientific evaluation pipeline.

The successfully exported structures are ordered according to the numeric
sample suffix in their filenames. This order is fixed before common scientific
evaluation and is never changed using the GCMC values reported in this work.
Any property score used internally by MOFDiff is used only by its native
generation pipeline and is not treated as the final adsorption value.

\textit{EGMOF}~\citep{hanEGMOFEfficientGeneration} is used as a task-conditioned candidate generator for the
CO$_2$ and H$_2$ tasks. It retains its released conditional generation
procedure, while the generated CIF structures lie within the
PorMake-defined topology--node--linker design space.

EGMOF is allocated the same budget of 2,000 candidate proposals as the
other methods. Each generated sample consumes one proposal slot,
regardless of whether it can be successfully converted into a CIF
structure.

The EGMOF proposal order is fixed before downstream scientific
evaluation and is not changed using the GCMC values reported in this
work. Successfully exported CIFs enter the common evaluation workflow,
whereas construction or export failures remain recorded as unsuccessful
proposals and consume their original budget slots.

\textit{GA} performs a conventional constraint-aware evolutionary search over
the same PorMake topology--node--linker design space used by Random Search and
\OURS{}. Each individual is encoded by a topology, a set of node building
blocks (NBBs), and an optional set of edge building blocks (EBBs). Candidate
validity is enforced throughout the search. A topology must provide supported
coordination-number slots; every NBB must match the coordination number of its
assigned topology slot; a blueprint may contain at most three distinct NBBs
and three EBBs; and every mapped candidate must contain at least one
metal-bearing NBB. Node reuse across compatible topology slots is allowed, and
unassigned edge slots remain direct topology connections.

The initial population contains 100 unique randomly sampled valid candidates.
The algorithm subsequently proposes batches of 100 offspring until the common
budget of 2,000 candidate proposals is exhausted. Parent selection uses
tournaments of size three, and five elite individuals are retained between
generations. Crossover is applied with probability 0.90. A child inherits the
topology of one parent and draws compatible node and edge components from both
parents, after which the resulting blueprint is repaired to satisfy the
selected topology. Per-component NBB and EBB mutation is applied with
probability 0.10, topology mutation with probability 0.05, and EBB-count
mutation with probability 0.10. Five percent of each offspring batch consists
of randomly sampled valid immigrants. Exact duplicate candidate identifiers
are rejected, and all stochastic operations use the recorded experimental
seed.

The fitness value is the externally simulated absolute adsorption uptake under
the corresponding gas, temperature, and pressure condition. Only candidates
returning a finite verified uptake participate in fitness-based selection.
Construction, charge-assignment, or GCMC failures remain in the ordered
proposal record and consume their original proposal slots, but they are not
assigned an artificial zero fitness. The GA does not use the knowledge graph,
literature evidence, LLM planning, historical design memory, or self-evolving
strategy updates.

\textit{\OURS{}} searches the PorMake topology--node--linker space using structured MOF
knowledge and accumulated task-specific experience. Proposed specifications
are validated against the same local compatibility rules used by Random Search
before being instantiated as CIF structures. The LLM guides component
selection and strategy refinement but does not directly predict the final
adsorption uptake. Candidate order follows the recorded execution trajectory.

\subsection{Controlled Evaluation and Fairness}

For Random Search, GA, \OURS{}, and all ablation variants, the PorMake component
libraries, structural compatibility rules, duplicate policy, maximum framework
size, task conditions, structure construction, charge assignment when required,
GCMC adsorption simulation, output parser, and evaluation metrics are held
fixed. Auxiliary geometric descriptors are not used as GA fitness signals.
These controlled methods differ in how candidate specifications are selected
and how previously evaluated outcomes are used.

MOFDiff uses its native design space and generation representation.
EGMOF, GA, Random Search, and \OURS{} generate candidates within the
PorMake-defined topology--node--linker design space, although their
candidate-generation mechanisms differ. In particular, EGMOF retains
its released conditional generation procedure, whereas GA, Random
Search, and \OURS{} use their respective search procedures over the
PorMake component space. We preserve the released generation
procedures of MOFDiff and EGMOF but remove evaluator-specific
advantages after CIF generation: all parseable
CIFs are processed by the same task-specific downstream workflow. Internal
predictions, conditioning values, weighted descriptor errors, and LLM
judgments are not reported as ground-truth properties. No candidate is
manually promoted, demoted, or reordered using its final GCMC result.

Exact duplicate candidate identifiers are removed within each method and task.
Candidates that fail CIF parsing, geometric characterization, charge
assignment when required, or GCMC simulation remain in the diagnostic record
but do not receive an artificial zero uptake. Only finite absolute-loading
values obtained under the correct gas, temperature, and pressure are included
in property-ranking metrics.

\subsection{Ablation Configurations}

We evaluate three controlled variants of \OURS{}:

\begin{itemize}
    \item \textbf{w/o Knowledge} removes the knowledge graph and
    literature-derived evidence while retaining outcome-conditioned reflection
    and strategy reuse;
    \item \textbf{w/o Self-Evolving} retains external knowledge but disables
    persistent strategy distillation and reuse across rounds;
    \item \textbf{w/o Both} removes both external knowledge enhancement and
    persistent self-evolution, yielding an LLM-guided tool-using search under
    the same structural constraints.
\end{itemize}

All variants use the same LLM configuration, PorMake design space, task
condition, candidate budget, compatibility rules, and scientific evaluator.
Prompts retain the same task and output schema, with the ablated evidence
fields removed or disabled.

\subsection{Proposal budgets and Metrics}

For every method, the complete candidate trajectory is defined by its
original proposal order. A proposal consumes one budget slot regardless
of whether structure construction or downstream scientific evaluation
succeeds. For a proposal budget $B$, metrics are computed from the
successfully evaluated candidates appearing within the first $B$
proposals:
\begin{equation}
B\in\{200,500,1000,2000\}.
\end{equation}
Candidates are never reordered using their final simulated uptake.
For GA, the proposal trajectory consists of the initial population followed by
offspring in recorded generation order.

Let $\mathcal{P}_B$ denote the first $B$ candidate proposals in the
original search trajectory, and let
\[
\mathcal{Y}_B =
\left\{
y(x):
x\in\mathcal{P}_B,\;
x\text{ successfully completes the required evaluation}
\right\}
\]
denote their finite verified uptake values. We report
\begin{align}
\mathrm{Best}@B &= \max_{y\in\mathcal{Y}_B}y,\\
\mathrm{T10}@B &=
\frac{1}{|\operatorname{Top}_{10}(\mathcal{Y}_B)|}
\sum_{y\in\operatorname{Top}_{10}(\mathcal{Y}_B)}y,\\
\mathrm{T50}@B &=
\frac{1}{|\operatorname{Top}_{50}(\mathcal{Y}_B)|}
\sum_{y\in\operatorname{Top}_{50}(\mathcal{Y}_B)}y.
\end{align}
H90 and H95 are the absolute numbers of successfully evaluated
candidates within the proposal budget whose uptake values meet or exceed the
90th-percentile and 95th-percentile thresholds of the corresponding Random
Search pool:
\begin{equation}
\mathrm{H}_{p}@B =
\sum_{y\in\mathcal{Y}_B}
\mathbb{I}\!\left[
y \ge q_{p}^{\mathrm{Random}}
\right],
\qquad p\in\{0.90,0.95\}.
\end{equation}
The percentile thresholds are computed independently for each gas,
temperature, and pressure condition and are then fixed for all methods
within that task. In Table~\ref{tab:main_results}, H90 and H95 correspond to
$\mathrm{H}_{0.90}@2000$ and $\mathrm{H}_{0.95}@2000$.

\section{Knowledge-Engine Details}\label{app:knowledge_engine}

\begin{figure}[h]
    \centering
    \includegraphics[width=\columnwidth]{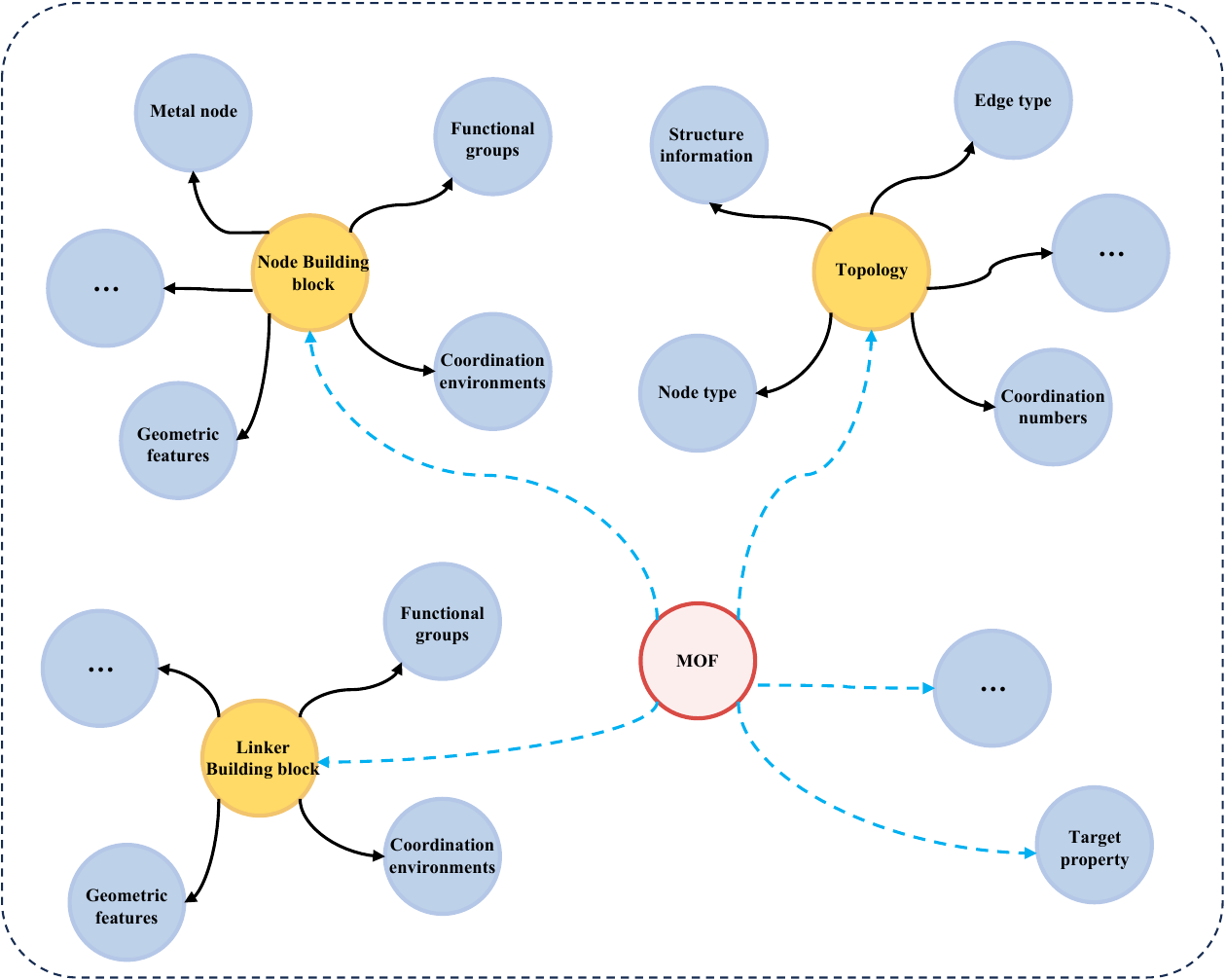}
    \caption{Schematic organization of the structured MOF knowledge
    graph. The KG organizes 2,404 topologies, 648 node building blocks
    (NBBs), and 219 edge building blocks (EBBs), together with their
    structural and chemical attributes. Generated candidates are
    written back to the KG and linked to their constituent components,
    evaluation conditions, verified properties, and diagnostic
    outcomes.}
    \label{fig:KG}
\end{figure}

The main entity types and their relationships in the KG are illustrated in Figure~\ref{fig:KG}.

\section{MOFAgent Experimental Configuration}
\label{app:agent_configuration}

\subsection{Design Space and Executability Constraints}

Each PorMake candidate is represented by a topology, one or more compatible
node building blocks, and optional edge building blocks. The topology defines
the required connection slots and coordination numbers. Before construction,
every proposed specification is checked against the corresponding rule table;
specifications with missing slots, incompatible coordination numbers, unknown
component identifiers, or duplicate topology--component assignments are
rejected. Successfully validated specifications are instantiated by
PorMake~\citep{leeComputationalScreeningTrillions2021}. The same limit is applied to
Random Search, \OURS{}, and the controlled ablation variants.

\subsection{LLM and Search Settings}

Table~\ref{tab:app_agent_settings} summarizes the principal agent settings in
the experiment configuration. The same LLM and decoding configuration are
used for \OURS{} and all ablation variants. The LLM generates design intent
and revises strategy representations; it does not update its model parameters
during search.

\begin{table}[t]
\centering
\footnotesize
\renewcommand{\arraystretch}{1.08}
\setlength{\tabcolsep}{3.4pt}
\caption{Principal MOFAgent configuration.}
\label{tab:app_agent_settings}
\begin{tabularx}{\columnwidth}{@{}>{\raggedright\arraybackslash}p{0.38\columnwidth}>{\raggedright\arraybackslash}X@{}}
\toprule
\textbf{Setting} & \textbf{Value} \\
\midrule
LLM & GPT-5-mini \\
Decoding temperature & 0.2 \\
Candidates executed per run & 30 \\
Transition to informed search & At least 50 historical records or available task strategy/knowledge evidence \\
Reflection summary & Top 10 and bottom 5 evaluated candidates \\
LLM parameter update & None \\
\bottomrule
\end{tabularx}
\end{table}

The initialization stage emphasizes broad coverage of topology,
coordination-number, and edge-signature families. Its target composition is
40\% simple, 40\% medium-complexity, and 20\% complex specifications. The
informed optimization stage removes random generation and prioritizes
knowledge-grounded candidates. Unless an ablation disables a source, the
candidate-source policies are those in Table~\ref{tab:app_source_policy}.

\begin{table}[t]
\centering
\footnotesize
\renewcommand{\arraystretch}{1.08}
\setlength{\tabcolsep}{3.5pt}
\caption{Candidate-source proportions used by the two search stages.}
\label{tab:app_source_policy}
\begin{tabularx}{\columnwidth}{@{}>{\raggedright\arraybackslash}p{0.24\columnwidth}>{\raggedright\arraybackslash}X@{}}
\toprule
\textbf{Stage} & \textbf{Source composition} \\
\midrule
Initialization
& Random 0.70; KG 0.10; similarity 0.10; strategy 0.05; literature 0.05 \\
Optimization
& Random 0.00; KG 0.40; similarity 0.35; strategy 0.15; literature 0.10 \\
\bottomrule
\end{tabularx}
\end{table}

These proportions specify the intended composition of the candidate pool, not
the final acceptance rate. Every candidate must still pass the same structural
compatibility, so the realized pool may deviate when a source
produces invalid or duplicate specifications.

\subsection{Knowledge Inputs}

The planner receives four forms of task-relevant evidence: structured KG
evidence, literature-derived design knowledge, similarity-based component
expansions, and task-specific strategy memory. KG evidence supplies explicit
entities and relations involving topologies, metal-containing nodes, organic
linkers, functional groups, and reported structure--property associations.
Literature evidence provides compact mechanism and design cards. Similarity
expansion introduces components related by topology family, coordination
number, metal group, or linker functionality. Strategy memory summarizes
patterns distilled from previously evaluated candidates under the same task
condition.

The evidence sources are used to construct bounded topology, node, and linker
pools. The LLM selects preferred features and seed components from these pools;
it is not permitted to bypass the local rule tables or directly invent an
executable component identifier. Evidence references and the resulting design
rationale are stored with each accepted candidate to support later analysis.

\subsection{Outcome-Conditioned Self-Evolution}

After each evaluation round, the reflection module receives a compact task
record containing the objective, current design intent, top-performing
candidates, weak candidates, geometric descriptors, available failure
diagnostics, summaries of retrieved evidence, and the current task strategy.
The default reflection view contains the top 10 and bottom 5 candidates from
the round. It does not replay the entire raw execution history.

The reflection output records successful patterns, unsuccessful or invalid
patterns, preferred topologies and component features, combinations to avoid,
and suggested mutation directions. These fields are written to a
condition-specific strategy namespace. Consequently, evidence learned for
CO$_2$ at 0.15~bar is not automatically treated as equivalent to evidence for
CO$_2$ at 0.5~bar or H$_2$ at 2~bar. The updated strategy conditions later
candidate scoring and component selection without changing the LLM weights.


\subsection{Prompt Templates}
\label{app:prompt_templates}

The production pipeline uses separate prompts for design-intent formation,
candidate-blueprint proposal, and outcome reflection. The templates below
retain the instructions and output fields used in the implementation.
Runtime payloads are replaced by bracketed placeholders because their
contents vary by task and round. The reflection prompt is issued in Chinese
in the implementation; Prompt~C is a faithful English translation for
readability.

\begin{tcolorbox}[
  mofpromptbox,
  title={Prompt A: Design-Intent Formation},
  title after break={Prompt A: Design-Intent Formation (continued)}
]

\textbf{System Instruction}\par
You are the PlannerAgent of a MOF design system. You must reason before
candidate generation. Output JSON only.\par

\medskip
\textbf{Runtime Context}\par
Task profile:
\texttt{\{task\_profile\}}\par

Search stage:
\texttt{\{search\_stage\}}\par

Objective runtime parameters:
\texttt{\{objective\_runtime\}}\par

KG evidence pack:
\texttt{\{kg\_pack\}}\par

Wiki mechanism and structure pack:
\texttt{\{wiki\_pack\}}\par

Grounded topology/NBB/EBB profiles:
\texttt{\{structure\_profiles\}}\par

Strategy memory:
\texttt{\{strategy\_bias\}}\par

Knowledge skills (design-process and mechanism playbooks):
\texttt{\{knowledge\_skills\}}\par

\medskip
\textbf{Rules}\par
1. In the initialization stage, broad legal exploration is allowed.\par

2. In the optimization stage, do not use random exploration; exploit the
best KG, wiki, strategy, and mechanism evidence.\par

3. Propose compact blueprints with at most
\texttt{\{MAX\_NBB\_PER\_BLUEPRINT\}} distinct NBBs and
\texttt{\{MAX\_EBB\_PER\_BLUEPRINT\}} distinct EBBs.\par

4. Select NBB/EBB choices from the candidate pools; do not place the
entire pool in one blueprint.\par

5. Do not cap topology diversity. Rule tables validate legality later,
and atom count is the hard size constraint.\par

\medskip
\textbf{Output Schema}\par
Return
\texttt{reasoning\_trace},
\texttt{design\_hypotheses},
\texttt{preferred\_topology\_features},
\texttt{preferred\_nbb\_features},
\texttt{preferred\_ebb\_features},
\texttt{avoid\_features},
\texttt{seed\_topologies},
\texttt{seed\_nbbs},
\texttt{seed\_ebbs},
\texttt{mutation\_rules}, and
\texttt{target\_value}.

\end{tcolorbox}

\begin{tcolorbox}[
  mofpromptbox,
  title={Prompt B: Candidate-Blueprint Proposal},
  title after break={Prompt B: Candidate-Blueprint Proposal (continued)}
]

\textbf{System Instruction}\par
You are the CandidateDesign phase. Propose
\texttt{\{n\}} MOF blueprints. Output JSON only.\par

\medskip
\textbf{Runtime Context}\par
Objective:
\texttt{\{objective\_runtime\}}\par

Design intent:
\texttt{\{design\_intent\}}\par

Available grounded profiles and seed names:
\texttt{\{structure\_profiles\}}\par

Recent rejected candidates and validation errors:
\texttt{\{rejected[-20:]\}}\par

Strategy constraints and preferences:
\texttt{\{strategy\_bias\}}\par

Knowledge candidate board:
\texttt{\{knowledge\_candidate\_board\}}\par

Search stage:
\texttt{\{search\_stage\}}\par

\medskip
\textbf{Important Instructions}\par
1. Propose three buckets using the specified quotas:
\texttt{exploit},
\texttt{adjacent\_innovation}, and
\texttt{far\_innovation}.\par

2. When possible, use
\texttt{metal\_swap},
\texttt{linker\_functionalize},
\texttt{linker\_length\_shift},
\texttt{topology\_shift}, or
\texttt{coordination\_match}.\par

3. During optimization, use no purely random proposal; each candidate
must cite KG, wiki, or strategy evidence.\par

4. Use real topology/NBB/EBB names from grounded profiles. Prefer the
knowledge candidate board, while allowing evidence-supported
recombination.\par

5. Rule tables validate legality. Repair a failed proposal by replacing
the incompatible topology, NBB, or EBB.\par

\medskip
\textbf{Output Schema}\par
For each candidate, return
\texttt{topology},
\texttt{node\_building\_blocks},
\texttt{edge\_building\_blocks},
\texttt{design\_hypothesis},
\texttt{mechanism\_basis},
\texttt{expected\_effect},
\texttt{source},
\texttt{proposal\_bucket},
\texttt{mutation\_op},
\texttt{evidence\_refs},
\texttt{score}, and
\texttt{reasoning\_trace}.

\end{tcolorbox}

\begin{tcolorbox}[
  mofpromptbox,
  title={Prompt C: Outcome Reflection and Strategy Update},
  title after break={Prompt C: Outcome Reflection and Strategy Update (continued)}
]

\textbf{System Instruction}\par
You are an expert in reflection for MOF design. Analyze only the candidate
structures actually completed in the current round and cumulative evidence
from earlier rounds of the same task. Do not quote raw historical memory and
do not invent structures that were not simulated. Convert successes and
failures into topology/NBB/EBB/strategy recommendations for subsequent
rounds.\par

\medskip
\textbf{Runtime Context}\par
Target property:
\texttt{\{target\_property\}}\par

Geometry-property definitions:
\texttt{\{geometry\_hint\_text\}}\par

Compact reflection data:
\texttt{\{reflection\_payload\}}\par

\medskip
If KG or wiki evidence is empty or retrieval failed, base the reflection only
on final results from the current round and explicitly state that knowledge
evidence is insufficient.\par

\medskip
\textbf{Analysis Requirements}\par
1. Determine whether the KG/wiki knowledge plan and evidence agree with
the actual top candidates; identify which knowledge is supported and
which is not.\par

2. Identify strong topologies, NBBs, EBBs, and strategy tags, citing
target values and geometric properties as evidence.\par

3. Analyze joint effects rather than isolated entities:
topology--NBB/EBB synergy, complementarity or conflict among NBBs,
NBB--EBB interactions through metal sites, pore size, polarity, and mass,
and complementarity or dilution effects among EBBs.\par

4. Identify weak or risky combinations, but do not permanently exclude a
topology because of one failure.\par

5. Do not discuss GCMC, PACMOF, or Zeo++ execution details, file paths, or
debug metadata; discuss only material-design decisions.\par

6. End with an executable strategy: which topologies, NBBs, EBBs, and
synergistic combinations to prioritize, and which to retain only for
exploration.

\end{tcolorbox}

These prompts expose a strict separation between language-model decisions and
scientific execution. The model produces design intent, grounded component
identifiers, candidate blueprints, and strategy updates; rule-table validation,
PorMake construction, and scientific simulation determine whether a proposal
is executable and how it performs.


\subsection{Representative Runtime Instantiation}
\label{app:prompt_instantiation}

To make the bracketed runtime placeholders in
Appendix~\ref{app:prompt_templates} concrete, we provide an abridged
instantiation from the CO$_2$ adsorption task at 298~K and 0.15~bar.
The example illustrates how KG evidence, literature-derived mechanisms,
strategy memory, candidate proposals, and simulation feedback are represented
and transformed across the planning--proposal--reflection pipeline.


\begin{tcolorbox}[
  mofpromptbox,
  title={Example A: Instantiated Design-Intent Context},
  title after break={Example A: Instantiated Design-Intent Context (continued)}
]

\textbf{\texttt{\{task\_profile\}}}\par
Task:
maximize absolute CO$_2$ uptake.\par

Adsorbate:
CO$_2$.\par

Temperature:
298~K.\par

Pressure:
15,000~Pa (0.15~bar).\par

Evaluation metric:
\texttt{CO2\_absolute\_\_mol\_kg}.\par

Optimization direction:
\texttt{maximize}.\par

\medskip
\emph{Function: defines the scientific target, operating condition,
evaluation metric, and executable size constraint.}\par

\medskip
\textbf{\texttt{\{search\_stage\}}}\par
\texttt{optimization}\par

\medskip
\emph{Function: disables purely random proposals and requires new candidates
to exploit or extend grounded evidence and accumulated strategies.}\par

\medskip
\textbf{\texttt{\{objective\_runtime\}}}\par
\texttt{property}:
\texttt{CO2\_absolute\_\_mol\_kg}.\par

\texttt{direction}:
\texttt{maximize}.\par

\texttt{temperature\_K}:
\texttt{298}.\par

\texttt{pressure\_Pa}:
\texttt{15000}.\par

\texttt{unit}:
\texttt{mol/kg}.\par

\medskip
\textbf{\texttt{\{kg\_pack\}}}\par
\texttt{N245}:
mononuclear Sm(III)--carboxylate,
3-connected node.\par

\texttt{N270}:
Ga$_3$-$\mu_3$-oxo carboxylate,
6-connected node.\par

\texttt{N572}:
mononuclear Sm--carboxylate,
5-connected node.\par

\texttt{E182}:
short 2-connected N--N/O-bridged linker with an
$X$--$X$ distance of 3.113~\AA.\par

\texttt{E146}:
short N-rich 2-connected heterocyclic linker with an
$X$--$X$ distance of 3.642~\AA.\par

\texttt{E58}:
rigid aromatic sulfonyl-containing linker with multiple O atoms.\par

\medskip
\emph{Function: grounds symbolic component identifiers in explicit metal
identity, composition, connectivity, functional groups, and geometry.}\par

\medskip
\textbf{\texttt{\{wiki\_pack\}}}\par
1. Accessible pore-facing N/O groups can strengthen CO$_2$ affinity
through polar and Lewis-basic interactions.\par

2. Accessible metal cations or metal-rich coordination environments can
enhance CO$_2$--framework interactions.\par

3. Additional functionality should not excessively increase framework
mass or obstruct the accessible pore space.\par

\medskip
\emph{Function: supplies literature-derived adsorption mechanisms,
applicability conditions, and possible failure modes.}\par

\medskip
\textbf{\texttt{\{strategy\_bias\}}}\par
Preferred topology:
\texttt{zbu}.\par

Preferred NBBs:
\texttt{N245},
\texttt{N270}, and
\texttt{N572}.\par

Preferred EBBs:
\texttt{E182},
\texttt{E132},
\texttt{E226},
\texttt{E146}, and
\texttt{E58}.\par

Proposal allocation:
\texttt{exploit=0.60},
\texttt{adjacent\_innovation=0.30}, and
\texttt{far\_innovation=0.10}.\par

Relevant operations:
\texttt{similar\_transfer},
\texttt{EBB\_single\_swap}, and
\texttt{EBB\_deletion}.\par

\medskip
\textbf{\texttt{\{knowledge\_skills\}}}\par
\texttt{metal-site enrichment}:
retain metal-containing nodes when their gravimetric cost remains
acceptable.\par

\texttt{short-polar-linker refinement}:
prioritize compact N/O-rich EBBs while monitoring pore accessibility.\par

\texttt{similar-topology transfer}:
reuse promising building-block patterns in structurally compatible
topologies.\par

\texttt{single-factor EBB comparison}:
modify one co-linker at a time to estimate its marginal contribution.\par

\end{tcolorbox}

\paragraph{Interpretation of Example A.}
The planner receives more than a generic instruction to maximize adsorption.
The task and objective fields define the thermodynamic condition and metric;
the KG pack grounds symbolic topology and building-block identifiers in
chemical and geometric properties; the literature pack supplies
mechanism-level priors and their applicability conditions; and strategy
memory converts cumulative feedback into weighted component preferences and
executable structural operations.


\begin{tcolorbox}[
  mofpromptbox,
  title={Example B: Instantiated Candidate-Blueprint Proposal},
  title after break={Example B: Instantiated Candidate-Blueprint Proposal (continued)}
]

\medskip
\textbf{\texttt{\{objective\_runtime\}}}\par
Maximize absolute CO$_2$ uptake at 298~K and 15,000~Pa,
reported in mol\,kg$^{-1}$.\par

\medskip
\textbf{\texttt{\{design\_intent\}}}\par
Retain the metal-containing
\path{zbu+N245+N270+N572}
scaffold and preserve \texttt{E182} as a common EBB motif.
Generate controlled co-linker variants to test whether compact and
polar combinations improve site exposure and gravimetric CO$_2$
uptake.\par

\medskip
\textbf{\texttt{\{structure\_profiles\}}}\par
Topology:
\texttt{zbu}.\par

NBBs:
\texttt{N245/N270/N572}.\par

Candidate EBBs:
\texttt{E132/E182/E226/E146/E58}.\par

\medskip
\textbf{\texttt{\{rejected[-20:]\}}}\par
Rejected combinations containing incompatible topology--NBB
connectivity is supplied
as negative constraints.\par

\medskip
\textbf{\texttt{\{strategy\_bias\}}}\par
Retain the fixed topology--NBB scaffold.\par
Prioritize \texttt{E182}.\par
Use controlled EBB replacement or deletion.\par
Avoid purely random multi-component changes.\par

\medskip
\textbf{\texttt{\{knowledge\_candidate\_board\}}}\par
Baseline candidate:\par
\path{zbu+N245+N270+N572+E146+E182}\par

Adjacent variant 1:\par
\path{zbu+N245+N270+N572+E182+E58}\par

Adjacent variant 2:\par
\path{zbu+N245+N270+N572+E182}\par

\medskip
\textbf{Representative Candidate Output}\par

\texttt{topology}:
\texttt{zbu}.\par

\texttt{node\_building\_blocks}:
\texttt{[N245, N270, N572]}.\par

\texttt{edge\_building\_blocks}:
\texttt{[E182, E58]}.\par

\texttt{design\_hypothesis}:
retain the metal-rich node combination and the compact
N/O-containing \texttt{E182} motif while testing an O-rich rigid
co-linker.\par

\texttt{mechanism\_basis}:
the metal-containing nodes and polar EBB environment may strengthen
CO$_2$--framework interactions, provided that pore accessibility and
gravimetric efficiency are preserved.\par

\texttt{expected\_effect}:
increase accessible polar interaction sites without introducing a long
or highly flexible linker.\par

\texttt{proposal\_bucket}:
\texttt{adjacent\_innovation}.\par

\texttt{mutation\_op}:
\texttt{EBB\_single\_swap}.\par

\texttt{evidence\_refs}:\par
\texttt{KG}:
N245, N270, N572, E182, and E58.\par

\texttt{Literature}:
polar groups, accessible metal environments, and pore accessibility.\par

\texttt{Strategy}:
zbu transfer, E182 priority, and EBB single-swap.\par

\texttt{score}:
high priority for scientific evaluation.\par

\end{tcolorbox}

\paragraph{Interpretation of Example B.}
The proposal is explicitly grounded in three evidence sources. KG profiles
determine chemically meaningful topology and building blocks, literature
knowledge provides the expected adsorption mechanism and its limitations,
and strategy memory transforms accumulated outcomes into executable
operations such as similar-topology transfer and single-factor EBB
replacement. The language model therefore proposes a traceable material
hypothesis rather than an unconstrained symbolic combination.


\begin{tcolorbox}[
  mofpromptbox,
  title={Example C: Instantiated Outcome Reflection and Strategy Update},
  title after break={Example C: Instantiated Outcome Reflection and Strategy Update (continued)}
]

\textbf{\texttt{\{target\_property\}}}\par
\texttt{CO2\_absolute\_\_mol\_kg};
higher is better.\par

\medskip
\textbf{\texttt{\{geometry\_hint\_text\}}}\par
Preferred LCD range:
9.0--13.5~\AA.\par

Preferred accessible-volume range:
0.3--0.9~cm$^3$\,g$^{-1}$.\par

A chemically favorable motif should be retained only when pore
accessibility and gravimetric efficiency remain acceptable.\par

\medskip
\textbf{\texttt{\{reflection\_payload\}}}\par
Chronologically related and completed candidates:\par

\medskip
\path{zbu+N245+N270+N572+E132+E182+E226}\par
CO$_2$ uptake:
3.20~mol\,kg$^{-1}$.\par

\medskip
\path{zbu+N245+N270+N572+E132+E182+E58}\par
CO$_2$ uptake:
3.25~mol\,kg$^{-1}$.\par

\medskip
\path{zbu+N245+N270+N572+E146+E182}\par
CO$_2$ uptake:
3.54~mol\,kg$^{-1}$.\par

\medskip
\path{zbu+N245+N270+N572+E182+E58}\par
CO$_2$ uptake:
4.96~mol\,kg$^{-1}$.\par

\medskip
\path{zbu+N245+N270+N572+E182}\par
CO$_2$ uptake:
5.35~mol\,kg$^{-1}$.\par

\medskip
\textbf{KG-Supported Observation}\par
The metal-containing
\texttt{N245/N270/N572}
combination is retained throughout the trajectory. The short
N/O-containing \texttt{E182} linker is inherited by every adjacent
candidate.\par

\medskip
\textbf{Literature-Supported Observation}\par
The persistence of a compact polar linker is consistent with the
literature mechanism that accessible polar environments can strengthen
CO$_2$ affinity. Its effectiveness remains conditional on maintaining
pore accessibility and acceptable framework mass.\par

\medskip
\textbf{Strategy-Supported Observation}\par
The trajectory follows the stored
\texttt{similar\_transfer},
\texttt{EBB\_single\_swap}, and
\texttt{EBB\_deletion}
operations. The topology--NBB scaffold remains fixed while individual
co-linkers are replaced or removed.\par

\medskip
\textbf{Outcome-Conditioned Strategy Update}\par
Prioritize topology:
\texttt{zbu}.\par

Retain NBB combination:
\texttt{N245/N270/N572}.\par

Promote EBB:
\texttt{E182}.\par

Retain for controlled exploration:
\texttt{E58} and
\texttt{E146}.\par

Reduce the priority of:
multi-EBB combinations that increase framework mass or reduce accessible
space without improving uptake.\par

Next operation:
retain \texttt{E182} and perform one-factor EBB replacements or deletions
around the same topology--NBB scaffold.\par

\medskip
\textbf{Resulting Self-Evolution Loop}\par
KG and literature evidence provide chemically grounded priors;\par
strategy memory transforms those priors into executable mutations;\par
scientific simulation identifies supported and unsupported motifs;\par
the reflection module updates topology/NBB/EBB preferences;\par
and subsequent rounds reuse effective motifs with higher priority.\par

\end{tcolorbox}

\paragraph{Interpretation of Example C.}
The reflection stage does not merely summarize the best candidate.
It compares the chronological simulation trajectory with the retrieved KG,
literature, and strategy evidence. In this example, the recurrent inheritance
of \texttt{E182} and the increase from 3.20 to 5.35~mol\,kg$^{-1}$ support
promoting this motif in subsequent rounds. The resulting
evidence-to-action-to-feedback loop operationalizes both knowledge enhancement
and self-evolution in MOFAgent.

\paragraph{Overall Evidence Flow.}
The representative instantiation demonstrates that external knowledge is not
used only as textual background. KG evidence identifies chemically and
geometrically meaningful components, literature evidence supplies
structure--property mechanisms and boundary conditions, and strategy memory
turns these signals into topology transfer, component reuse, replacement, and
deletion operations. Scientific simulation then provides objective feedback,
allowing the agent to retain supported motifs, revise unsupported hypotheses,
and progressively update its structural search policy.

\section{Scientific Evaluation Protocol}
\label{app:scientific_protocol}

\subsection{Overview}

All methods are evaluated using task-specific branches of a common
structure-to-property workflow. Geometric characterization is performed on
the original generated CIF before any charge assignment. CO$_2$ simulation
uses PACMOF-charged structures, whereas H$_2$ simulation uses the original CIF
without framework charges:
\begin{align}
\text{CO$_2$:}\quad
&\mathrm{CIF}\rightarrow\mathrm{Zeo{++}}\rightarrow\mathrm{PACMOF}
\rightarrow\mathrm{RASPA\ GCMC},\\
\text{H$_2$:}\quad
&\mathrm{CIF}\rightarrow\mathrm{Zeo{++}}\rightarrow\mathrm{RASPA\ GCMC}.
\end{align}

Table~\ref{tab:app_scientific_settings} summarizes the principal settings.

\begin{table*}[t]
\centering
\footnotesize
\renewcommand{\arraystretch}{1.12}
\setlength{\tabcolsep}{4.0pt}
\caption{Scientific tools and principal numerical settings.}
\label{tab:app_scientific_settings}
\begin{tabularx}{\textwidth}{@{}p{2.3cm}p{2.0cm}>{\raggedright\arraybackslash}X@{}}
\toprule
\textbf{Stage} & \textbf{Tool} & \textbf{Configuration} \\
\midrule
Structure construction
& PorMake
& Topology-aware assembly of compatible node and edge building blocks; \\
Geometric characterization
& Zeo++
& Probe and channel radii 1.86~\AA; 10,000 Monte Carlo samples; high-accuracy
pore-diameter mode; $D_i$, $D_f$, $D_{if}$, density, surface area, pore volume,
and accessible void fraction recorded. \\
CO$_2$ charge assignment
& PACMOF
& Framework partial charges predicted from the uncharged CIF and written to a
charged CIF; applied to all methods in both CO$_2$ tasks. \\
CO$_2$ adsorption
& RASPA2
& 298~K; 0.15 or 0.5~bar; GenericMOFs framework parameters; TraPPE CO$_2$;
12.0-\AA\ cutoff; PACMOF charges; Ewald precision $10^{-4}$; 2,000
initialization and 5,000 production cycles. \\
H$_2$ adsorption
& RASPA2
& 77~K; 2~bar; GenericMOFs framework parameters; H2\_PFH\_UFF;
pseudo-Feynman--Hibbs correction; 12.8-\AA\ cutoff; no framework charges;
5,000 initialization and 10,000 production cycles. \\
\bottomrule
\end{tabularx}
\end{table*}

\subsection{Structure Construction and Initial Validation}

PorMake-space candidates specify a topology, one or more node building blocks,
and optional edge building blocks. Coordination numbers are checked against
the node and edge slots required by the topology before structure generation.
Incompatible or incomplete specifications are rejected without invoking the
scientific evaluator. Exact duplicate topology--node--linker specifications
are removed within a run.

After construction, each CIF is checked for a valid periodic cell and atom-site
records. We apply no method-specific repair within the common
evaluator. MOFDiff and EGMOF structures retain the geometries exported by
their native pipelines, and PorMake structures retain their constructed
periodic geometries. All accepted frameworks are treated as rigid during
GCMC simulation.

\subsection{Geometric Characterization}

Zeo++~\citep{zeopp} is applied to the original CIF before charge assignment.
The probe and channel radii are both 1.86~\AA, surface-area and pore-volume
calculations use
10,000 Monte Carlo samples, and high-accuracy mode is used for pore-diameter
analysis. We retain the largest included sphere diameter $D_i$, largest free
sphere diameter $D_f$, and largest included sphere diameter along the free
sphere path $D_{if}$. Density, gravimetric and volumetric accessible surface
areas, accessible pore volume, and accessible void fraction are also recorded.

These descriptors support interpretation and reflection but do not replace the
GCMC target. A structure that cannot be processed by Zeo++ is recorded as a
geometric-evaluation failure rather than assigned an LLM- or surrogate-derived
value.

\begin{figure*}[h]
    \centering
    \includegraphics[
        width=\textwidth
    ]{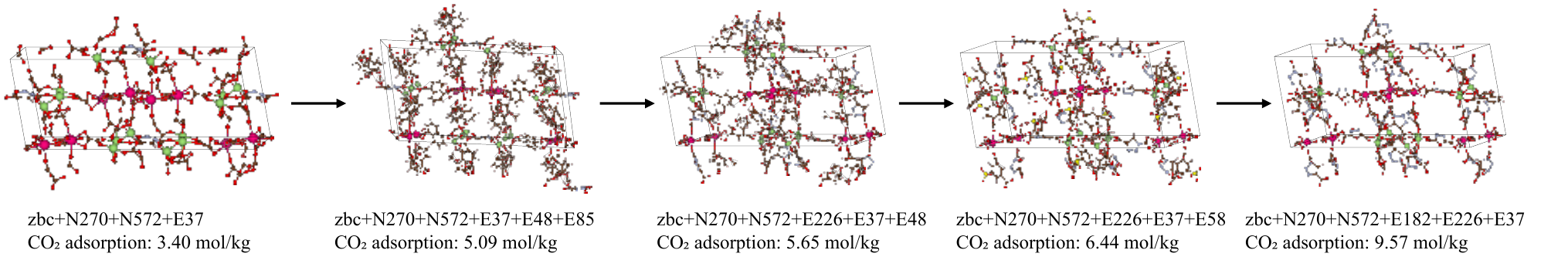}
    \caption{
    Representative self-evolution trajectory for CO$_2$ adsorption under
    the fixed \texttt{zbc+N270+N572} topology--NBB scaffold. The EBB
    composition evolves from \texttt{E37} to
    \texttt{E37/E48/E85}, \texttt{E226/E37/E48},
    \texttt{E226/E37/E58}, and \texttt{E182/E226/E37},
    while the absolute CO$_2$ uptake increases monotonically from
    3.40 to 9.57~mol\,kg$^{-1}$.
    }
    \label{fig:self_evolution_case}
    \Description{
    Five chronologically ordered MOF structures sharing the zbc topology
    and the N270 and N572 node building blocks. Their edge building blocks
    are progressively modified, and their absolute CO2 adsorption values
    increase from 3.40 to 5.09, 5.65, 6.44, and 9.57 mol per kilogram.
    }
\end{figure*}

\subsection{CO$_2$ Framework Charge Assignment}

For both CO$_2$ tasks, PACMOF~\citep{pacmof} assigns framework partial charges
from the generated CIF geometry. The resulting charges are written to the atom
sites of
a charged CIF, which is then supplied to RASPA. The same charge-assignment
procedure is applied to Random Search, MOFDiff, EGMOF, \OURS{}, and the
ablation variants. Charge-assignment failures are retained in the diagnostic
record and are not assigned an adsorption value.

H$_2$ candidates do not pass through PACMOF. Their RASPA inputs use
\texttt{UseChargesFromCIFFile no} and \texttt{ChargeMethod None}.

\subsection{RASPA GCMC Simulations}

Single-component absolute uptake is evaluated using
RASPA2~\citep{raspa}.
Frameworks are rigid and periodic. For each structure, the unit cell is
replicated so that
the perpendicular supercell width is at least twice the van der Waals cutoff
in every lattice direction. The initial number of adsorbate molecules is zero.
The primary parsed property is absolute gravimetric loading in
mol\,kg$^{-1}$.

\paragraph{CO$_2$ adsorption.}
CO$_2$ simulations are performed at 298~K and either 0.15 or 0.5~bar. The two
tasks differ only in external pressure. Framework van der Waals parameters are
taken from the RASPA GenericMOFs collection, and CO$_2$ is represented by the
TraPPE model~\citep{trappe}. The van der Waals cutoff is 12.0~\AA. PACMOF
charges are read from the charged CIF, and electrostatics are evaluated by
Ewald summation with
precision $10^{-4}$.

Each simulation uses 2,000 initialization cycles followed by 5,000 production
cycles. Translation, rotation, reinsertion, and swap moves are enabled with
relative probabilities 0.5, 0.5, 0.5, and 1.0, respectively. The same schedule
is used for all methods and both CO$_2$ pressures.

\paragraph{H$_2$ adsorption.}
H$_2$ adsorption is evaluated at 77~K and 2~bar using RASPA2. Framework
electrostatics are neglected by setting
\texttt{UseChargesFromCIFFile no} and \texttt{ChargeMethod None}.
Framework--adsorbate van der Waals interactions are described using the
customized \texttt{H2\_PFH\_UFF} force field. This force field is derived
from the RASPA GenericMOFs force-field files, with the interaction associated
with the H$_2$ center-of-mass site modified from a conventional
Lennard--Jones potential to a pseudo-Feynman--Hibbs Lennard--Jones potential
to approximately account for quantum effects at cryogenic temperature. A van der Waals cutoff of 12.8~\AA\ is used.

For each framework, the unit-cell replication factors are determined
automatically from the CIF lattice parameters so that the perpendicular
supercell width is at least twice the van der Waals cutoff in every lattice
direction. Each simulation uses 5,000 initialization cycles, no additional
equilibration cycles, and 10,000 production cycles. Translation, reinsertion,
and swap moves are assigned equal relative weights of 1.0, where the swap
move performs molecular insertion and deletion in the grand-canonical
ensemble. The reported objective is the absolute gravimetric H$_2$ uptake
in mol\,kg$^{-1}$.

\subsection{Result Processing and Failure Handling}

Outputs from PorMake, Zeo++, PACMOF, and RASPA are associated through a
normalized candidate identifier. Each successful record retains the source
method, original candidate identifier, topology and component metadata when
available, geometric descriptors, charge-assignment status, gas, temperature,
pressure, and simulated uptake.

A candidate contributes a numerical value to Best, T10, T50, H90,
and H95 only if the required RASPA run returns a finite absolute-loading
value under the correct task condition. Nevertheless, every proposal
consumes one budget slot. Failures during construction, geometry
analysis, charge assignment, RASPA execution, or result parsing remain
in the ordered proposal trajectory but contribute no uptake value and
no hit. They are not assigned an artificial zero uptake.

\section{Additional Analyses and Reproducibility}
\label{app:additional_analyses}

\subsection{Candidate-Pool Accounting}

The proposal pool, successfully constructed CIF pool, and scientifically
evaluated pool are recorded separately. Every method is allocated the
same proposal budget, and failed construction or evaluation attempts
remain in the ordered trajectory and consume proposal slots. The recorded outcomes at each stage of the evaluation pipeline are
summarized in Table~\ref{tab:app_pool_accounting}.

For a budget $B$, the analysis considers the first $B$ proposals.
Best, T10, T50, H90, and H95 are then computed from the subset of those
proposals that successfully return finite verified uptake values.
This distinction preserves a common proposal budget without treating
a failed scientific tool call as a physically meaningful zero-uptake
measurement.

\begin{table}[t]
\centering
\footnotesize
\renewcommand{\arraystretch}{1.08}
\setlength{\tabcolsep}{3.5pt}
\caption{Candidate-pool accounting retained for each method and task.}
\label{tab:app_pool_accounting}
\begin{tabularx}{\columnwidth}{@{}>{\raggedright\arraybackslash}p{0.29\columnwidth}>{\raggedright\arraybackslash}X@{}}
\toprule
\textbf{Stage} & \textbf{Recorded outcome}\\
\midrule
Proposal
& Source, order, requested topology/components, and conditioning value
when applicable\\
Rule validation
& Compatibility and duplicate status \\
CIF construction
& Exported structure identifier or construction failure \\
Geometry
& Zeo++ status and available pore descriptors \\
Charge assignment
& PACMOF status for CO$_2$; marked not applicable for H$_2$ \\
Adsorption
& RASPA status, task condition, and finite absolute uptake when successful \\
\bottomrule
\end{tabularx}
\end{table}

\subsection{Random-Search Reference Thresholds}

The H90 and H95 thresholds are computed once for each task using the
complete successfully evaluated Random Search pool obtained within its
2,000-proposal budget. A candidate from any method is counted as a hit
when its verified uptake is at least the corresponding fixed threshold.

Because H90 and H95 are absolute counts, the Random Search values are
approximately $0.10N_{\mathrm{eval}}^{\mathrm{Random}}$ and
$0.05N_{\mathrm{eval}}^{\mathrm{Random}}$, respectively, where
$N_{\mathrm{eval}}^{\mathrm{Random}}$ is the number of successful
Random Search evaluations within the 2,000-proposal budget. Small
deviations may occur because of ties at the quantile boundary.

\subsection{Evidence-Supported Self-Evolution Case}
\label{sec:self_evolution_case}

Figure~\ref{fig:self_evolution_case} presents a representative
chronological self-evolution trajectory under a fixed
\texttt{zbc+N270/N572} scaffold. The topology and node building blocks
remain unchanged, while the edge building blocks are progressively
modified through addition, replacement, and recombination. Each adjacent
candidate explicitly inherits structural information from its predecessor:
\texttt{E37} is retained throughout the chain, and \texttt{E226} emerges
in the third candidate and is subsequently reused. The corresponding
absolute CO$_2$ uptake increases monotonically from 3.40 to 5.09, 5.65,
6.44, and finally 9.57~mol\,kg$^{-1}$.

This trajectory is consistent with the knowledge-enhanced
self-evolution mechanism of MOFAgent. KG evidence grounds the topology,
NBBs, and EBBs in their structural identities and connectivity
constraints; literature-derived knowledge provides structure--property
priors concerning metal-containing nodes, pore chemistry, and
accessibility; and strategy memory converts these priors and previous
simulation outcomes into executable EBB refinement operations. Simulation
feedback then promotes repeatedly successful motifs in subsequent rounds.
The trajectory therefore illustrates an evidence-to-action-to-feedback
process rather than a collection of isolated high-performing structures.

\end{document}